\documentclass[sigconf,10pt]{acmart}

\renewcommand\footnotetextcopyrightpermission[1]{}
\setcopyright{none}
\acmConference[]{}{}{}
\acmYear{2027}
\acmDOI{}
\acmISBN{}

\usepackage{booktabs}
\usepackage{multirow}
\usepackage{xspace}
\usepackage{subcaption}
\usepackage{paralist}

\newcommand{\sys}{\textsc{Etak}\xspace}
\newcommand{\bench}{MMI-Nav\xspace}

\newcommand\blfootnote[1]{%
  \begingroup
  \renewcommand\thefootnote{}\footnote{#1}%
  \addtocounter{footnote}{-1}%
  \endgroup
}

\begin{document}

\title{\textsc{Etak}: {General Embodied Navigation with Evolving Associative Memory and Agentic Harness}}

\settopmatter{authorsperrow=1}
\author{Yuxuan Yan$^{1}$, Shiqi Jiang$^{2 \dagger}$, Siru Chen$^{1}$, Ruichun Ma$^{2}$, Yifan Yang$^{2}$\\Xin Ding$^{3}$, Ting Cao$^{4}$, Qianqian Yang$^{1}$, Zhiguo Shi$^{1}$, Yuanchao Shu$^{1 \dagger}$}
\affiliation{\institution{$^{1}$Zhejiang University \quad $^{2}$Microsoft Research\\ $^{3}$University of Science and Technology of China \quad $^{4}$Tsinghua University}\country{}}
\renewcommand{\shortauthors}{Yan et al.}

\begin{abstract}
General embodied navigation requires a robot to understand requests in any form and reach the right place in any environment. We present \sys, which combines an off-the-shelf vision-language model (VLM) and an off-the-shelf VLN model. At its core is Evolving Associative Memory (EAM), built on the insight that environment knowledge should stay close to raw experience and evolve with every task. EAM keeps the robot's trajectories, raw frames, and task outcomes. It associates fragments from different trajectories by semantic region to infer routes the robot has never traveled in full, and each new task confirms or corrects these associations. An agentic navigation harness lets the VLM supervise the whole task while the VLN model executes local goals, and multi-level verification catches and corrects errors during execution. We compare \sys with 15 state-of-the-art methods (six map-based methods and nine VLN models) on HM3D-OVON, A-EQA, and MMI-Nav, a challenging multi-modal instruction navigation benchmark we propose. Despite requiring no training, \sys outperforms all baselines on every metric across the three benchmarks. Over the strongest baseline on each benchmark, it achieves \textbf{absolute improvements} of 25.0\% in success rate on HM3D-OVON, 24.2\% in LLM-Match on A-EQA, and 31.8\% to 37.7\% in success rate on MMI-Nav.

The code is available at \url{https://github.com/I-ESC/Etak}, and the dataset is available at \url{https://huggingface.co/datasets/iesc/MMI-Nav}.
\end{abstract}

\maketitle
\fancyhead[LE]{}
\fancyhead[RO]{}
\blfootnote{$\dagger$ Corresponding authors.}
\section{Introduction}
\label{sec:intro}

\begin{figure}[t]
  \centering
  \includegraphics[width=\columnwidth]{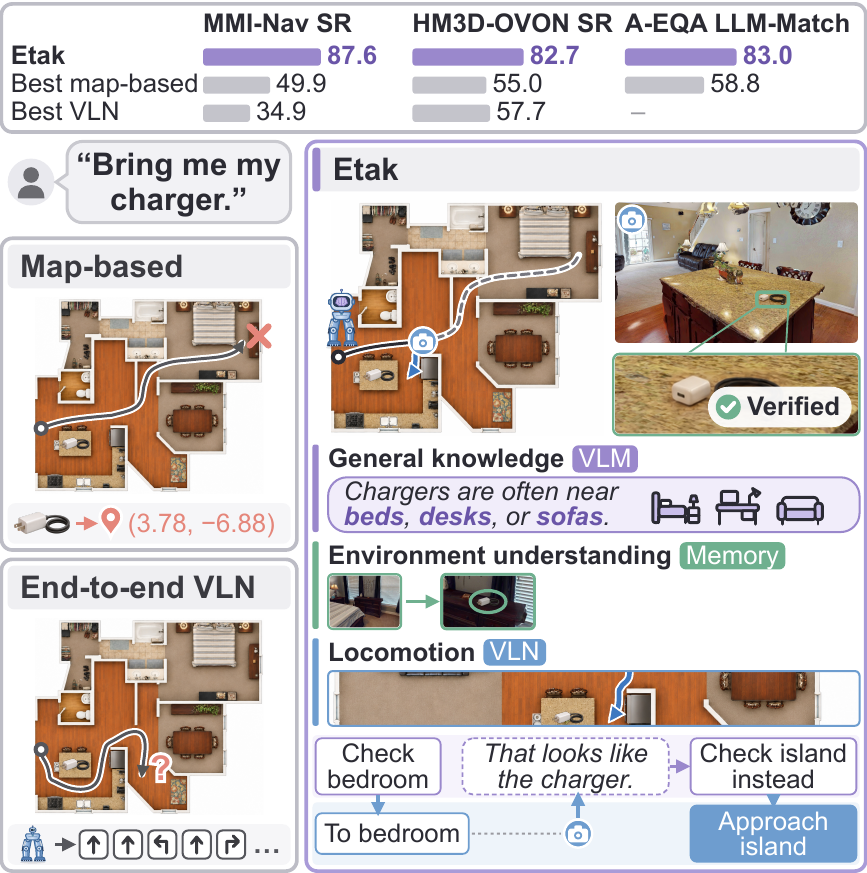}
  \caption{Comparison of map-based navigation, end-to-end VLN, and \sys. Map-based navigation goes to a stale coordinate, and end-to-end VLN searches without knowledge of the home. \sys combines general knowledge (VLM), environment understanding (EAM), and locomotion (VLN) to find and verify the target.}
  \Description{Three approaches to the request ``Bring me my charger.'' Map-based navigation follows a stored coordinate to the bedroom and fails. End-to-end VLN wanders through the home. Etak checks the bedroom, sees the charger on the kitchen island, approaches it, and verifies it.}
  \label{fig:intro}
\end{figure}

A long-standing goal of embodied AI is a robot that, like a human, can understand any request in any environment and reach the right place to fulfill it~\cite{anderson2018evaluation,deitke2022retrospectives}. Over the years, navigation research has moved toward this goal by progressively relaxing its constraints. Goals have expanded from coordinates~\cite{anderson2018evaluation} to objects~\cite{chaplot2020semexp,gadre2023cows,yokoyama2024ovon}, language descriptions~\cite{anderson2018r2r,krantz2020vlnce}, images~\cite{krantz2023iin}, and even implicit human needs~\cite{qian2026intentionnav}. Environments have expanded from known scenes with pre-built maps~\cite{hess2016cartographer,macenski2020marathon2} to unseen ones~\cite{zhou2023esc,yokoyama2024vlfm}. Tasks have expanded from a single type to many~\cite{khanna2024goatbench,majumdar2024openeqa,zhang2025uninavid}, and robots from one platform to diverse embodiments~\cite{cheng2025navila,zhang2026navfom}.

These efforts share a common vision, \emph{general embodied navigation}, in which a robot is not limited by the form of the goal, the environment, the task, or its embodiment, and can serve people reliably over long periods. Unlike previous navigation tasks, its requests often do not say where to go, and the right place depends on the specific environment. For example, when a user says ``Bring me my charger,'' common sense suggests where chargers usually are, but where this charger actually is depends on this particular home and may change from day to day, as illustrated in Figure~\ref{fig:intro}.

Realizing general embodied navigation therefore requires three core capabilities:
\begin{inparaenum}[1)] 
    \item {general knowledge}, the ability to apply general knowledge of the world to interpret requests and infer where the target may be, e.g., a charger is usually near a bed, a desk, or a sofa; 
    \item {environment understanding}, the ability to apply knowledge of the specific environment, i.e., what regions it has, how they connect, what each contains, and how it changes over time, e.g., knowing that this charger was last seen on the dresser in the bedroom and how to get there; and 
    \item {locomotion}, the ability to move reliably in physical space, e.g., perceiving traversable areas, avoiding obstacles, and controlling its own body to reach the intended place. 
\end{inparaenum} 
All three are indispensable.

{
Recent advances make two of the three capabilities available off the shelf.
General-purpose vision-language models (VLMs)~\cite{openai2026gpt6astra,google2026gemini4carbon,qwen2026qwen38} acquire general knowledge through large-scale pre-training.
End-to-end vision-language navigation (VLN) models~\cite{wei2026dualvln,zhang2026navfom,cai2025navdp} provide reliable short-range locomotion~\cite{wang2026lightnav,lei2026navmcp}.
Environment understanding is different: it concerns one particular environment, so it cannot come from pre-training and must be built in that environment.
Existing methods keep environment knowledge in one of two forms: map-based navigation keeps it explicitly in a map, and end-to-end VLN models keep it implicitly in network weights.
As discussed next, neither grows this knowledge from the robot's past tasks.
}

Map-based navigation builds an explicit map of the environment, such as a geometric map~\cite{hess2016cartographer,murartal2017orbslam2}, a semantic map~\cite{chaplot2020semexp,mccormac2017semanticfusion}, an open-vocabulary map~\cite{huang2023vlmaps,jatavallabhula2023conceptfusion}, or a scene graph~\cite{hughes2022hydra,gu2024conceptgraphs,werby2024hovsg}, and plans paths on it~\cite{macenski2020marathon2}.
Recent work further lets foundation models select targets on the map~\cite{shah2022lmnav,rana2023sayplan,yin2024sgnav,xu2024mobilityvla}.
A map can be enriched and updated, but what it records is decided before any task arrives.
Observations are abstracted into a predefined, task-agnostic representation as the map is built, and anything outside it is discarded, including information that later tasks may need.
A map also keeps a snapshot of the environment rather than the robot's experience, so it misses both how the environment changes and how past tasks went.
Even with foundation models, the robot's environment understanding is therefore bounded by what the map keeps.

End-to-end VLN models map instructions and observations directly to actions with a single network~\cite{anderson2018r2r,krantz2020vlnce,zhang2024navid}, and recent work scales them with more data to more tasks and embodiments~\cite{zhang2025uninavid,cheng2025navila,wei2025streamvln,wei2026dualvln,zhang2026navfom}.
Their environment knowledge is learned into the weights and fixed once the model is trained.
It is bounded by the training data, so the model generalizes poorly beyond it, and its success rate drops sharply on requests unlike those it was trained on (see \S\ref{sec:eval}).
The weights are also hard to update, since retraining is costly and erodes the general capabilities of the underlying VLM~\cite{hancock2026vlm2vla,yu2026twinbrainvla}.
Although such a model reaches short-range goals within view reliably, it cannot accumulate knowledge from past tasks in the environment it serves.

{
This points to a natural design: take general knowledge from an off-the-shelf VLM and locomotion from an off-the-shelf VLN model, and build environment understanding on top of them.
Both models are used without training, which preserves their general capabilities.
Two gaps, however, remain before such a system can achieve general embodied navigation.
}

The first gap is how to build environment knowledge from the robot's experience, i.e., its past trajectories, the observations along them, and the task outcomes.
This knowledge must (i) preserve details, since future requests are unknown; (ii) associate trajectories to infer routes never traveled in full; and (iii) evolve with task outcomes, since associations may be wrong and the environment may change.

The second gap is how to coordinate the VLM and the VLN model at the task level.
The VLM understands the task but cannot move the robot, so it must hand short-range goals to the VLN model and track their execution.
This requires (i) expressing goals in a form both models handle; (ii) catching errors during execution, before they accumulate; and (iii) verifying completion, since reaching every short-range goal does not mean the request is fulfilled, e.g., the robot may reach the bedroom and find no charger there.

In this paper, we present \sys, a general embodied navigation system that combines an off-the-shelf VLM and an off-the-shelf VLN model without training either, and thus benefits directly as these models improve.
The core of \sys is the Evolving Associative Memory (EAM), which turns the robot's experience into environment knowledge that associates trajectories and evolves with every task, addressing the first gap.
An agentic navigation harness uses the VLM as the reasoner and the VLN model as the executor, and coordinates the two throughout each task, addressing the second gap.
The two designs are coupled: the harness brings EAM into the reasoner's context for each task and writes the task's outcome back into EAM, driving its evolution.

Specifically, EAM builds on the insight that environment knowledge should stay close to raw experience and evolve with every task.
It keeps raw trajectories to preserve details, associates their fragments by semantic region to infer routes never traveled in full, and lets each new task confirm or correct these associations.
The harness builds on the insight that the VLM should supervise the whole task while the VLN model executes short-range goals.
The VLM hands over each goal as a one-sentence description within a selected view, a form both models handle.
Multi-level verification then checks execution: the motion verifier screens every action with rules, the progress verifier periodically checks progress with the VLM, and only the conservative task verifier can declare completion.
For long tasks, the harness also compresses older history and orders the context by change frequency to reuse the KV cache.

We first evaluate \sys on two public benchmarks, HM3D-OVON~\cite{yokoyama2024ovon} for open-vocabulary object navigation and A-EQA~\cite{majumdar2024openeqa} for embodied question answering, and compare it with 15 state-of-the-art baselines: six map-based methods~\cite{yang2025threedmem,huang2025msgnav,ruan2025bscnav,ge2026evomemnav,zhu2025mtu3d,hou2024topofield} and nine VLN models~\cite{zhang2024navid,zhang2025uninavid,ding2026adanav,chen2025astranavworld,xue2026omninav,internvlan1team2025internvlan1,dang2026rynnbrain,zhou2026navgpt3,wang2026lightnav}.
\sys outperforms all baselines on every metric of both benchmarks.
On HM3D-OVON, it achieves a success rate (SR) of 82.7\% and an SPL of 50.8\%, absolute improvements of 25.0\% and 16.8\% over the strongest baseline.
On A-EQA, it achieves an LLM-Match of 83.0\% and an LLM-SPL of 71.0\%, both 24.2\% higher.
With a weaker VLM, Qwen3.8-Max~\cite{qwen2026qwen38}, as the reasoner, \sys still leads by 14.3\% in SR on HM3D-OVON and 16.7\% in LLM-Match on A-EQA, suggesting that the improvement comes mainly from the design of \sys rather than from a particular VLM.

We further propose MMI-Nav, a multi-modal instruction navigation benchmark.
Existing benchmarks usually give the goal in a single form, so they cannot test whether a robot understands requests in different forms and finds a specific target in a specific environment.
MMI-Nav contains 2,545 tasks over 465 target instances in 31 scenes, and the robot must find the instance that meets the request and actively stop near it.
Its instructions take three forms that move progressively further from the target: an image of it, a text description of it, and a human instruction that expresses a need without naming it, e.g., ``My phone battery is low.''
On MMI-Nav, \sys achieves an SR of 93.4\%, 87.5\%, and 87.6\% on image instances, text instances, and human instructions, 35.4\%, 31.8\%, and 37.7\% higher than the strongest baseline, respectively.

In summary, we make the following contributions:
\begin{itemize} 
    \item We present \sys, a system towards general embodied navigation that combines an off-the-shelf VLM and an off-the-shelf VLN model without training either. 
    \item We design EAM, which builds evolving environment knowledge from the robot's raw experience, and an agentic navigation harness, which coordinates the VLM and the VLN model through multi-level verification.
    \item We propose MMI-Nav, a benchmark of 2,545 tasks over 465 target instances in 31 scenes, which evaluates general embodied navigation with image, text, and human instructions. 
    \item \sys outperforms 15 state-of-the-art map-based methods and VLN models on every metric across HM3D-OVON, A-EQA, and MMI-Nav, with absolute improvements over the strongest baseline of 25.0\% in SR on HM3D-OVON, 24.2\% in LLM-Match on A-EQA, and 31.8\% to 37.7\% in SR on MMI-Nav. 
\end{itemize}

\section{Related Work}
\label{sec:motivation}

\begin{figure*}[t]
  \centering
  \includegraphics[width=0.95\linewidth]{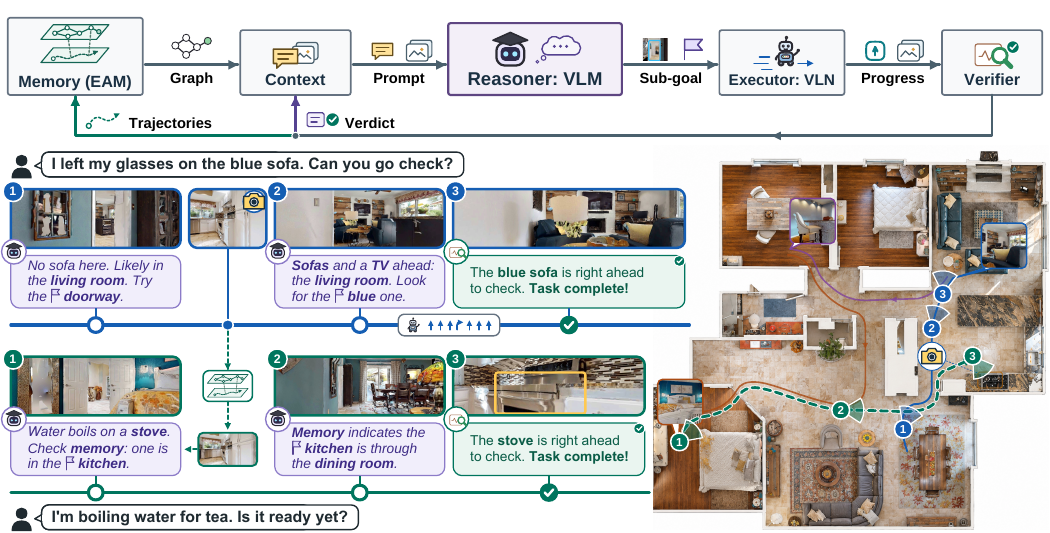}
  \caption{Overview of \sys. Top, the harness loops over the reasoner, executor, and verifier, while EAM supplies the graph to the context and receives each task's trajectory. Bottom, in two tasks in the same home, the kitchen seen during the first task is recalled from EAM to guide the later one.}
  \Description{Top: Memory passes a graph to Context, which builds the prompt for the VLM reasoner; the reasoner sends a sub-goal to the VLN executor, whose progress goes to the verifier; the verdict returns to context and trajectories return to memory. Bottom: two timelines with camera frames and reasoner messages for the requests to check for glasses on the blue sofa and to check whether the water for tea is ready, with both routes drawn on a floor plan.}
  \label{fig:overview}
\end{figure*}

\subsection{Map-Based Navigation}
\label{sec:bg:map}

Map-based navigation builds on a spatial representation of the environment for localization, planning, and control. Early methods build maps through geometric reconstruction and focus on improving the accuracy and robustness of mapping and localization to support reliable path planning and motion control~\cite{hess2016cartographer,murartal2017orbslam2,fox1997dwa,macenski2020marathon2}. Other methods represent the environment with topological structures, reducing the reliance on dense geometry~\cite{savinov2018sptm,chaplot2020nts}. These maps mainly describe spatial structure, and later research gradually adds semantics to them.

Semantic maps add object categories, open-vocabulary features, and relations among objects and rooms to this structure~\cite{chaplot2020semexp,gu2024conceptgraphs,hou2024topofield,huang2023vlmaps,hughes2022hydra,jatavallabhula2023conceptfusion,mccormac2017semanticfusion,rosinol2019kimera,werby2024hovsg}, associating semantic goals with spatial locations to support goal inference and exploration~\cite{chaplot2020semexp,zhou2023esc}.
As map semantics become richer, recent work further uses foundation models to select target locations.
These methods reason over the task and the map to choose where the robot goes next among observed areas and exploration frontiers~\cite{ge2026evomemnav,huang2025msgnav,ruan2025bscnav,yang2025threedmem,yin2024sgnav,zhu2025mtu3d}.
Even with foundation models, however, all the environment information behind their decisions still comes from the map.

The limitation of map-based navigation lies in how the map is built.
All observations are fused into one predefined representation, which is built and maintained by the mapping pipeline rather than by the agent's own world understanding.
This leads to three consequences.
(i) Map building is task-agnostic: observations are abstracted into the predefined representation as the map is built, and anything outside it is discarded.
(ii) A map keeps a snapshot of the environment rather than the robot's experience: its online updates~\cite{hughes2022hydra} keep the map consistent with the latest observations, so it records neither how the environment has changed nor how past tasks went.
(iii) A map relies on pose estimation to fuse observations~\cite{hess2016cartographer,murartal2017orbslam2}, and any pose drift in real deployment directly corrupts the knowledge it holds.

In contrast, \sys keeps the robot's raw experience, i.e., its trajectories, the observations along them, and task outcomes, in EAM, and lets the VLM interpret it on demand.
EAM evolves with every task and organizes experience by semantic region rather than metric coordinates.

\subsection{End-to-End VLN}
\label{sec:bg:vln}

Vision-language navigation (VLN) aims to enable robots to navigate from natural-language instructions and visual observations. Recent end-to-end VLN models build on pre-trained VLMs and are fine-tuned to map instructions and observations directly to actions~\cite{zhang2024navid,zhang2025uninavid,wei2025streamvln}. Subsequent work adds implicit memory, adaptive reasoning, and world models~\cite{zeng2026janusvln,ding2026adanav,chen2025astranavworld}, adopts intermediate representations~\cite{cheng2025navila,wei2026dualvln,xin2026agentvln}, and scales to more tasks and embodiments~\cite{zhang2026navfom,xue2026omninav,wang2026lightnav}. With these advances, current VLN models can reliably reach short-range goals within view.

Although end-to-end VLN models keep improving, they internalize all knowledge, including environment knowledge, into weights trained on navigation data.
As a result, they perform well in domain but generalize poorly beyond their training data.
As shown in \S\ref{sec:eval}, NavGPT-3, the strongest VLN baseline on HM3D-OVON, achieves an SR of 57.7\% there (in domain), whereas every VLN baseline stays below 35\% on the human instructions of MMI-Nav (out of domain).
The weights are also hard to update after deployment, so the robot cannot accumulate knowledge of the environment it serves.
Since the knowledge is implicit, the wrong belief behind a failure can be neither inspected nor corrected directly.

In contrast, \sys uses the VLN model only for short-range goals, where its trained locomotion is reliable, and reasons with the world knowledge of a pre-trained VLM.
Environment knowledge is kept explicit in EAM, so it can be checked and evolved with the robot's experience.

\subsection{Navigation with General-Purpose VLMs}
\label{sec:bg:vlm}

As general-purpose VLMs advance, a growing body of work uses their world knowledge and reasoning ability for navigation without training on navigation data.
Some methods let the VLM directly generate navigation actions step by step from its observations~\cite{yang2025embodiedbench, zhou2024navgpt, zhou2026navgpt3}.
Others use the VLM as a planner, which selects a geometric subgoal, such as a waypoint or a target location, and leaves it to a point-goal policy or a path planner to reach~\cite{shah2022lmnav}, discussed in \S\ref{sec:bg:map}.

However, these methods do not accumulate knowledge of the specific environment from past tasks.
A VLM knows that a charger is usually near a bed or a desk, but not where it is in this home, even if the robot's past trajectories already show it.
Existing memory designs do not turn such experience into knowledge a VLM can use.
LLM-based agents keep memory as text~\cite{openclaw2026,hermes2026,pi2026}, which cannot hold visual observations.
The video analytics system AVA~\cite{yan2026ava} keeps multi-modal memory but organizes it by time rather than space.
Navigation methods keep snapshots of explored regions~\cite{yang2025threedmem} or write back experience after each task~\cite{ge2026evomemnav}, but do not associate trajectories across tasks to infer routes never traveled in full.

Recent work also organizes VLM-based navigation with agent harnesses.
HarnessVLN~\cite{chen2026harnessvln} unifies training-free embodied navigation through an agent harness, and NavHarness~\cite{shi2026navharness} adapts goals for agentic VLN.
However, both focus on decision-making and execution within a single task and, like the methods above, do not accumulate knowledge of the environment from past tasks.
In contrast, \sys builds environment knowledge from the robot's raw experience with EAM, and its harness lets the VLM use this knowledge while supervising each task. We next present the design of \sys.

\section{\sys Overview}
\label{sec:overview}

\sys combines an off-the-shelf VLM and an off-the-shelf VLN model without training either.
As shown in Figure~\ref{fig:overview}, it consists of two parts.
The first is EAM, which organizes the robot's experience, i.e., its trajectories, the raw frames along them, and task outcomes, into environment knowledge for the VLM, and evolves this knowledge with every task (\S\ref{sec:memory}).
The second is the agentic navigation harness, which lets the VLM supervise the whole task while the VLN model executes local (short-range) goals.
The harness coordinates the two models through multi-level verification of motion, progress, and task completion, and manages the VLM's context to keep long-horizon tasks efficient (\S\ref{sec:design}).

Figure~\ref{fig:overview} shows \sys at work in a home that the robot has never seen. The first task is {``I left my glasses on the blue sofa. Can you go check?''} Seeing no sofa, the VLM infers from its world knowledge that the sofa is likely in the living room, selects the view containing the doorway, and describes the doorway in one sentence as a local goal for the VLN model. The verifier screens every action and periodically checks progress. Once sofas and a TV come into view, the VLM sets the blue sofa as the next local goal, and the task verifier confirms completion from a fresh view. 

On the way, the camera also captured the kitchen and its stove. This task did not need them, yet \sys keeps the whole trajectory with its raw frames in EAM. The robot then completes two other tasks and ends in a bedroom. Before the next task arrives, \sys organizes the three trajectories in EAM: it cuts them into fragments, groups the fragments by region, and links fragments that pass through the same region. Since the first and third trajectories both pass the dining room, EAM \emph{associates} a route from the bedroom through the dining room to the kitchen, although no trajectory has traveled it in full. The last task is {``I'm boiling water for tea. Is it ready yet?''} The VLM infers that {the water is boiled on} a stove, finds the kitchen in EAM's graph, and confirms the stove in the kept raw frames. It then follows the associated route to the kitchen, where the task verifier confirms that the stove is directly ahead. This outcome in turn confirms the associated route in EAM.

Next, we introduce the technical details of EAM and the agentic harness in \S\ref{sec:memory} and \S\ref{sec:design}, respectively.

\begin{figure}[t]
  \centering
  \includegraphics[width=0.95\linewidth]{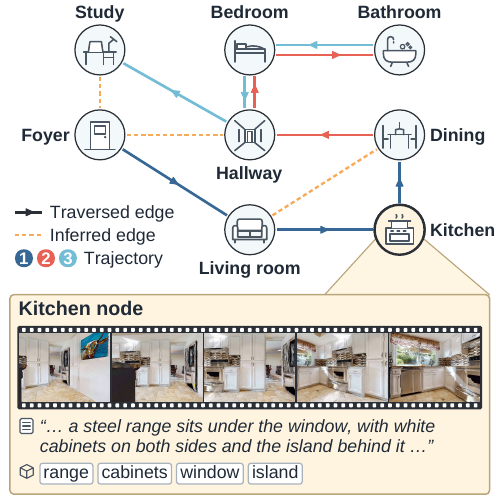}
  \caption{Associative graph of EAM. Nodes are semantic regions, and solid and dashed edges are traversed and inferred connections. Each node indexes the raw frames of its region, together with a description and distinctive objects.}
  \vspace{-1.5em}
  \label{fig:eam-topology}
\end{figure}

\begin{figure*}[t]
  \centering
  \includegraphics[width=\linewidth]{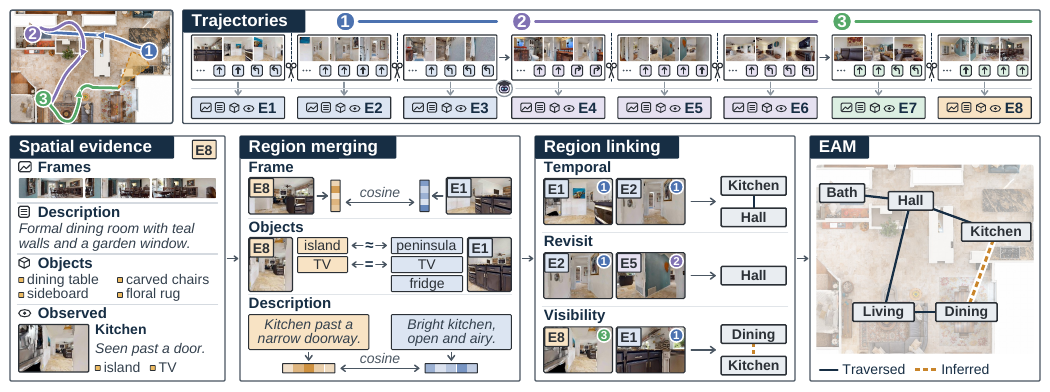}
  \caption{Construction of EAM. Trajectories are segmented into fragments by actions, and the VLM extracts spatial evidence from each fragment. Region merging groups the evidence of the same region into nodes by frames, descriptions, and objects, and region linking connects the nodes with traversed and inferred edges.}
  \label{fig:amg-construct}
  \Description{Top: three trajectories on a floor plan, each cut into memory fragments that yield spatial evidence E1 to E8. Bottom, left to right: the spatial evidence E8 with frames, description, objects and observed spaces; matching of two pieces of spatial evidence by frame, objects and description; temporal, revisit and visibility associations; and the resulting EAM with traversal and association edges.}
\end{figure*}

\section{Evolving Associative Memory}
\label{sec:memory}

Pre-training gives the VLM world knowledge, but the robot must learn about its specific environment on site.
EAM builds and revises that knowledge from experience: which regions the robot has encountered, how they connect, and what they contain.

EAM's design follows three principles.
First, {keep raw experience and index it with a region graph}.
A map's representation determines what it retains (\S\ref{sec:bg:map}), but later tasks may need details it discards.
EAM keeps task trajectories, their raw frames, and task outcomes.
A compact graph of semantic regions indexes this experience so the VLM can inspect relevant frames on demand.
Second, {associate across trajectories}.
EAM links trajectories that share a region or matches a region seen but not entered on one trajectory to a visit on another.
These links let the VLM infer routes that no single trajectory covers, so one task can inform many later tasks.
Third, {evolve with every task}.
When the robot traverses an inferred connection, EAM records it as traversed.
New trajectories also add or update region records.
When navigation stalls or task verification fails, the VLM reviews the execution to decide whether to revise the graph or record a lesson for later tasks.
During idle time, EAM reruns association across the graph to look for missed connections.

Next, we introduce the structure of the region graph (\S\ref{sec:mem:repr}), then explain how it is built (\S\ref{sec:mem:build}) and how it evolves (\S\ref{sec:mem:refine}).

\subsection{Associative Graph}

\label{sec:mem:repr}

The associative graph is EAM's index into the robot's raw task trajectories.
As shown in Figure~\ref{fig:eam-topology}, each node represents a \emph{semantic region}, which is a physical place that the VLM can recognize across viewpoints using semantic cues from camera frames. For example, the robot may see the same dining room from opposite sides on two tasks, but the graph indexes both sets of frames under the same node. The node points to the raw frames recorded there across tasks. It also stores a description of the region and lists its distinctive objects and the other regions visible from it.
A \emph{traversed edge} records a connection confirmed when the robot moved directly from one region to the other during a past task.
An \emph{inferred edge} marks a connection that the agent considers plausible based on past observations but that the robot has not yet traversed.

The associative graph aims to describe the environment, based on partial observations and grounded inference.
Each past task observes only the regions along its route and those visible from them.
The VLM interprets these observations, and the graph associates them across tasks to capture what each region looks like, what it contains, what is visible from it, and how regions connect, including connections inferred but not yet traversed.
It thus assembles local evidence into a description closer to the whole environment, whose inferences later tasks confirm or correct (\S\ref{sec:mem:refine}).
Details it omits remain in the raw frames it indexes.
This description does not need to be geometrically precise.
Unlike maps, which reconstruct geometry, the associative graph is designed solely for the VLM to reason about space over regions, their contents, and their relations.

In \sys, the VLM is the reasoner (\S\ref{sec:design}), and it uses the graph at two granularities.
At the coarse granularity, the text of the graph, including region descriptions, objects, and edges, stays in the reasoner's context throughout a task.
At every decision, the reasoner can infer which region the target is likely in and how to get there.
At the fine granularity, the graph points the reasoner to raw frames.
Some decisions depend on details that the text does not record, such as an object seen on an earlier task but irrelevant to it.
The reasoner then inspects the raw frames of the relevant region.

\vspace{-1em}
\subsection{Association-Driven Graph Construction}
\label{sec:mem:build}

\sys builds the associative graph from past task trajectories in four steps, as illustrated in Figure~\ref{fig:amg-construct}.
Segmentation cuts each trajectory into fragments.
Evidence extraction then turns each fragment into spatial evidence, one piece for each region the robot visits.
Region merging groups the evidence of the same region into nodes, first within each trajectory and then across trajectories.
Region linking finally connects these nodes with traversed and inferred edges.

\textbf{Segmentation.}
Trajectories with different starts, goals, and routes may still overlap locally, for example by passing through the same region.
To expose such overlaps, \sys cuts each trajectory into fragments based on the robot's actions, which require no visual processing yet reflect how the robot moves.
Small turns that cancel each other out usually keep the robot in the same area, whereas a large turn or a long forward stretch may take it into another.
\sys therefore accumulates the net turning angle and the forward distance, and makes a cut once a large turn is completed or the forward distance grows long (\S\ref{sec:impl}).
Action signals cheaply mark spatial transitions, so one continuous space is rarely split into several segments, which leaves fewer fragments for extraction in the later steps.

\textbf{Evidence extraction.}
Since fragments are cut by motion rather than by content, a fragment may pass through several regions, and a region may span several fragments.
\sys therefore has the VLM read the frames of each fragment in temporal order and produce one record for each region the robot visits.
We call such a record a piece of \emph{spatial evidence}:
\[
E = \{\textit{description},\ \textit{objects},\ \textit{frames},\ \textit{observed}\}.
\]
\textit{description} describes the region's stable features independently of viewpoint, \textit{objects} lists its distinctive objects, and \textit{frames} holds the raw frames.
\textit{observed} lists the regions seen from this region but not entered, each with its own \textit{description} and \textit{objects}.
Spatial evidence thus records both where the robot has been and what it has seen from there.
Region merging and linking operate on spatial evidence.

\textbf{Region merging.}
Merging requires deciding whether two pieces of spatial evidence refer to the same region.
\sys compares them with three cues, from the most direct to the softest.
Image similarity between \textit{frames} is the most direct but depends heavily on position and viewpoint.
Similarity between \textit{description}s is more semantic and can match the same region seen from different directions.
Overlap between \textit{objects} is the softest.
\sys pairs the objects of the two sides one-to-one by semantic similarity and measures their containment with Soft Overlap.
Since the cues need not agree, \sys combines them into one matching score:
\[
S(E, E') = \max\left\{ \frac{s_{\mathrm{img}}(E, E')}{\theta_{\mathrm{img}}},\ \frac{s_{\mathrm{desc}}(E, E')}{\theta_{\mathrm{desc}}},\ \frac{s_{\mathrm{obj}}(E, E')}{\theta_{\mathrm{obj}}} \right\},
\]
where $s_{\mathrm{img}}$, $s_{\mathrm{desc}}$, and $s_{\mathrm{obj}}$ are the three similarities and each $\theta$ is the corresponding threshold.
A score above $1$ means that at least one cue exceeds its threshold.
\sys merges evidence with $S(E, E') > 1$ in two passes, first between adjacent fragments of the same trajectory and then across trajectories.
For cross-trajectory candidates, which are more likely to be false matches, the VLM checks the raw frames of both sides before merging.

\textbf{Region linking.}
\sys links nodes in two ways, from what the robot has done to what it can infer.
If adjacent pieces of evidence on a trajectory fall into different nodes, the robot has moved directly between the two regions, and \sys connects them with a traversed edge.
Inferred edges reach beyond where the robot has been, and they build on what it has seen.
From a region, the robot often sees other regions that it does not enter.
\sys matches each such region in \textit{observed} against the evidence in nearby nodes (\S\ref{sec:impl}) with the same score $S$, and the VLM confirms the match against the raw frames.
Even a partly visible region can be matched through its \textit{objects}.
For example, a piano glimpsed through a doorway can match the evidence left when the robot entered that room on another task.
A confirmed match suggests that the two regions are adjacent and likely connected, so \sys adds an inferred edge between them.
The edge remains inferred until a later task traverses it (\S\ref{sec:mem:refine}).
With merged nodes and both kinds of edges, a path in the graph can combine segments of several trajectories into a route that no single trajectory covers.

\textbf{Discussion.}
\sys builds the graph by semantic association rather than geometric reconstruction.
It does not estimate poses or fuse observations in 3D, and it matches regions only by their frames, descriptions, and objects.
This design has three advantages.
First, without poses, the graph is not affected by pose drift, which corrupts the knowledge held by maps in real deployment (\S\ref{sec:bg:map}).
Second, construction is efficient, since segmentation uses only actions and the VLM reads each fragment once, whereas map-based methods run a perception pipeline on every frame.
\sys builds its graph in 2.45 minutes per scene, the shortest among the compared map-based methods (\S\ref{sec:overhead}).
Third, construction tolerates errors.
Semantic matching may merge two similar bedrooms into one node, but such an error does not persist, since later tasks verify the graph and correct it, which we introduce in detail in \S\ref{sec:mem:refine}.

\subsection{Task-Driven Graph Evolution}
\label{sec:mem:refine}

\begin{figure}[t]
  \centering
  \includegraphics[width=0.95\linewidth]{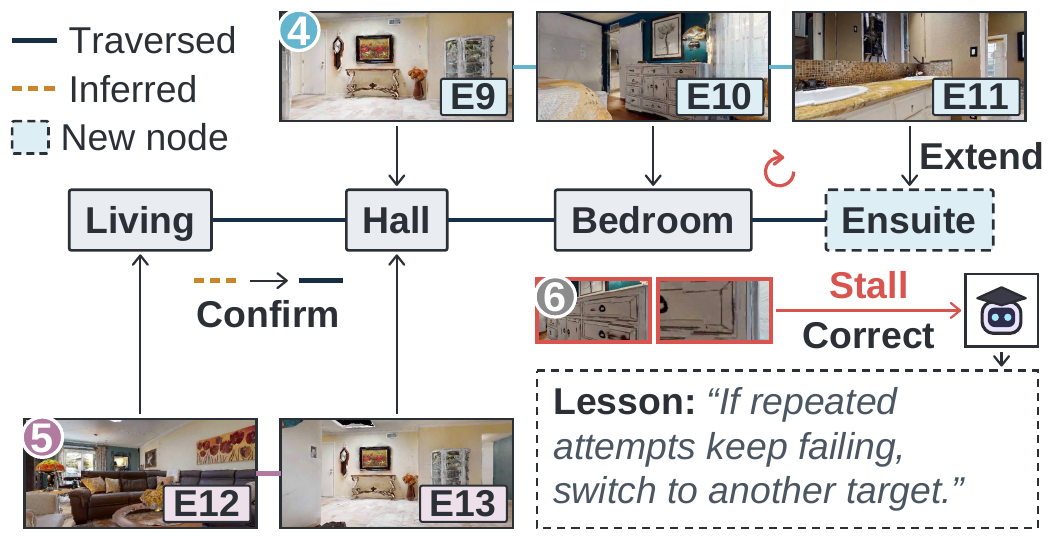}
  \caption{{Task-driven evolution of the EAM. A new task extends the graph with a new node, confirms an inferred edge once the robot traverses it, and corrects the graph or records a lesson after a failed attempt.}}
  \label{fig:amg-update}
  \Description{Trajectory 4 attaches spatial evidence E9 to E11 to the Hall and Bedroom nodes and adds a new Ensuite node; trajectory 5 attaches E12 and E13 to Living and Hall and turns their association edge into a traversal edge; trajectory 6 stalls at the Bedroom and the reasoner summarizes a lesson.}
  \vspace{-1em}
\end{figure}

The associative graph keeps improving as the robot performs tasks.
Each task produces a new trajectory and an outcome, which bring new observations and test the inferred relations in the graph.
\sys uses them to evolve the graph in four ways (Figure~\ref{fig:amg-update}).
After each task, it extends the graph with new observations, confirms inferred relations that the task verifies, and corrects errors that the task exposes.
During idle time, it consolidates the whole graph.

\textbf{Extend.}
A new trajectory mostly passes through regions that the graph already records, so \sys updates the graph incrementally instead of rebuilding it.
It segments the trajectory and extracts spatial evidence as in \S\ref{sec:mem:build}, and then compares each new piece with the existing nodes once.
A piece joins the best-matching node if its score exceeds $1.0$ and leads the second-best node by a margin $\delta$ (see \S\ref{sec:impl}), and the VLM confirms the match against the raw frames.
Otherwise, the piece forms a new node.
Joined evidence enriches the node with new objects, viewpoints, and visible regions.
When a new observation conflicts with the record, for example after furniture is moved, \sys updates the description to the latest observation and keeps all raw frames.
Since existing nodes and edges are not reorganized, the cost of an update grows only with the new content.

\textbf{Confirm.}
As in \S\ref{sec:mem:build}, \sys links adjacent nodes along the new trajectory with traversed edges.
When the trajectory covers an inferred edge, the robot has moved directly between its two regions, and the edge becomes a traversed edge.
A successful task that follows an associated route thus confirms the inferred edges along it, as in the tea example of \S\ref{sec:overview}.

\textbf{Correct.}
Failed attempts improve the graph as well, whether or not the task finally succeeds.
On the graph, they appear as abnormal patterns in parts of a trajectory, such as oscillating among a few nodes, stalling at one node, returning along an edge, or failing verification where the graph places the target.
\sys keeps these parts out of extension and confirmation, so that wrong judgments do not become facts in the graph.
Instead, the VLM compares their navigation history with the related records to locate the problem.
If a node mixes two similar regions, the VLM regroups its evidence against the raw frames and splits the node.
If an inferred edge turns out to be impassable, \sys removes it.
If a node's description cannot distinguish it from a similar region, the VLM adds distinguishing details, such as ``a painting hangs above the bed.''
If the problem lies in the navigation rather than the graph, the VLM records a lesson for later tasks, which is detailed in \S\ref{sec:design}.

\textbf{Consolidate.}
Because extension attaches evidence only on a clear match and adds no inferred edges, it may split a recorded region across nodes and leave some connections unlinked.
\sys fills these gaps during idle time by rerunning the association of \S\ref{sec:mem:build} over the whole graph.
The VLM then goes beyond pairwise scores, weighing several pieces of evidence together with the same cues to find further merges and connections.
\sys adds the new connections as inferred edges, leaving later tasks to confirm or remove them.

\textbf{Discussion.}
Evolution is what allows construction to tolerate errors (\S\ref{sec:mem:build}).
Every task either confirms inferred relations or exposes errors, so both success and failure improve the graph.
To keep the graph current without delaying tasks, \sys splits evolution by cost, running light updates after each task and thorough consolidation only during idle time.
As the robot completes more tasks, the graph covers more of the environment, and its inferred relations become more reliable.

\section{Agentic Navigation Harness}
\label{sec:design}

\sys splits navigation across three parts, each doing what it does best.
The VLM is the \emph{reasoner}, which understands the task and decides what to do next.
The VLN model is the \emph{executor}, which turns each decision into movement.
EAM is the \emph{memory}, which provides knowledge of the specific environment (\S\ref{sec:memory}).
Neither model is trained, so both keep their general capabilities.
The agentic navigation harness coordinates the three parts throughout a task.
It keeps control with the reasoner, lends it to the executor for each movement, brings EAM into the reasoner's context, and writes the task's outcome back into EAM.
\S\ref{sec:reasoner} presents this loop, including how the reasoner hands each goal to the executor in a form that both models handle.
\S\ref{sec:verify} catches errors during execution and judges completion against the task.
\S\ref{sec:context} keeps the context affordable as tasks grow long.

\subsection{Reasoner--Executor Loop}
\label{sec:reasoner}\label{sec:exec}

\begin{figure}[t]
  \centering
  \includegraphics[width=0.95\linewidth]{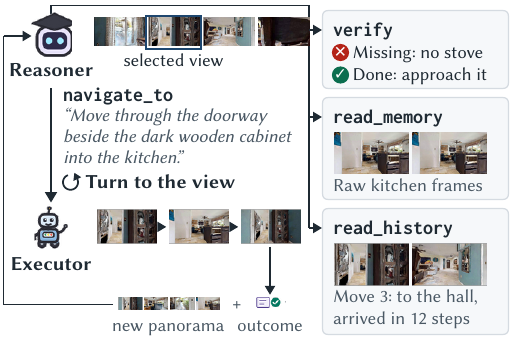}
  \caption{Reasoner--executor loop. The reasoner (VLM) calls one of four tools, and the harness returns each result to its context. For \texttt{navigate\_to}, the harness passes the executor (VLN) a one-sentence local goal that names landmarks in that view, a form that VLN models are trained to follow.}
  
  \Description{The reasoner can call four tools. For navigate\_to, the second of four panorama views is selected, the executor moves in segments, and the new panorama and movement outcome return to the reasoner. Verify reports missing evidence or completes the task, read\_memory returns raw frames from the EAM, and read\_history returns an earlier movement.}
  \label{fig:harness-handoff}
\vspace{-0.5em}
\end{figure}

The reasoner is the only part that understands the whole task, so \sys keeps control with it throughout.
The harness thus runs each task as a loop around the reasoner.
In each iteration, the reasoner reads its context and chooses one of four actions.
It can move toward a local goal (\texttt{navigate\_to}), verify the task (\texttt{verify}), read back earlier movements (\texttt{read\_history}), or view raw frames from memory (\texttt{read\_memory}).
The executor, the verifiers, and the memory act only on these requests and return their results to the context, so the reasoner sees the outcome of every action before deciding again.

The memory joins the loop at the two granularities of \S\ref{sec:mem:repr}.
When a task starts, the harness places the text of the associative graph in the context, together with the lessons attached to its nodes and edges.
The reasoner can thus infer at every decision where the target may be and how to get there.
When a decision needs a detail that this text does not record, the reasoner calls \texttt{read\_memory} to view the raw frames of the relevant region.
Since the graph changes only between tasks, its text stays fixed within a task, which improves KV cache reuse across decisions (\S\ref{sec:context}).

\begin{figure}[t]
  \centering
  \includegraphics[width=0.95\linewidth]{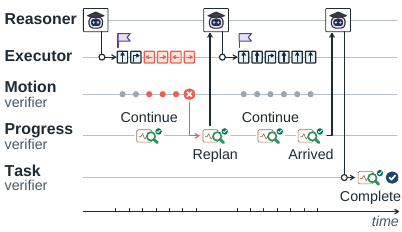}
  \caption{Hierarchical verification: the motion verifier checks every action with rules. The progress verifier checks the local goal at intervals and when the motion verifier detects ineffective motion. The task verifier checks if the task is completed.}
  \Description{Hierarchical verification with three levels. The motion verifier checks every action with rules. The progress verifier checks the local goal at intervals and when the motion verifier detects ineffective motion. The task verifier checks the original request when the reasoner calls verify.}
  \vspace{-1.5em}
  \label{fig:harness-verification}
\end{figure}

The graph tells the reasoner where to go next, but a VLM cannot judge distance and direction accurately enough to move the robot. When the reasoner calls \texttt{navigate\_to}, \sys therefore leaves the movement to the executor and passes it a {local goal}, a destination that lies within the current view and can be described in one sentence. A local goal matches what each model does well. The reasoner only needs to find the destination in an image and describe it, and the executor only needs to reach a goal it can see. To bring the destination into view, the reasoner selects the panorama view that contains it, and the harness turns the robot toward that view before handing the description to the executor (Figure~\ref{fig:harness-handoff}). The reasoner thus decides what to reach, and the executor works out how to reach it.

{The reasoner's instruction is constrained to one concise sentence that names the destination by landmarks in the selected view, without turns, step counts, or distances. This is an instruction format that VLN models readily understand.} The scope of the executor is a single movement toward one local goal, and its context is refreshed at the start of each movement. The harness lends it control only for this movement, and checks it along the way (\S\ref{sec:verify}). Control returns to the reasoner once the local goal is reached, the movement goes astray or stalls, or the step allowance runs out. The harness then writes a new panorama and the outcome of the movement into the context, from which the reasoner makes its next decision. When the task ends, the harness passes its trajectory and outcome to the EAM, which updates the graph for later tasks (\S\ref{sec:memory}).

\subsection{Hierarchical Verification}
\label{sec:verify}

After the harness lends control to the executor, the reasoner sees only the outcome of the movement. Errors can arise at three levels before and after this point. An action may be ineffective, a movement may drift away from its local goal, and the reasoner may misjudge whether the task is complete. Each level is checked against a different target and at a different cost. \sys therefore assigns one verifier to each level (Figure~\ref{fig:harness-verification}), so that each error is caught where it arises, before it propagates to a higher level and becomes more costly to correct.

\begin{figure}[t]
  \centering
  \includegraphics[width=0.95\linewidth]{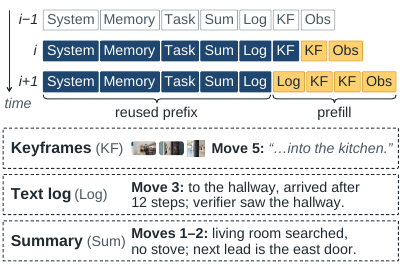}
  \caption{Cache-aware context management.}
  \Description{The history and observation follow the stable prefix. The oldest movements appear as a summary, older ones as a text log and recent ones with keyframes.}
  \label{fig:harness-context}
\end{figure}

\textbf{Motion verifier.} This verifier checks whether the executor's actions are effective. A VLN model may stand still, spin in place, or oscillate left and right. Such patterns appear only over a sequence of actions, and the action sequence alone is enough to reveal them. The motion verifier therefore applies rules to the recent actions after every step, which keeps the check cheap enough to run at every step. Once it detects such a pattern, it pauses the executor and calls the progress verifier to decide how the movement should proceed.

\textbf{Progress verifier.} Even with effective actions, the robot might drift away from the local goal or move past it. Detecting this requires comparing the current view with the local goal, so the VLM checks the movement every fixed number of steps, i.e., 16, and whenever the motion verifier calls it. At each check, the VLM either lets the movement continue or, once the robot has arrived or needs replanning, ends it and returns control to the reasoner. The harness also bounds each movement with a step limit.

\textbf{Task verifier.} Task completion must be judged against the original instruction, and an incorrect judgment directly determines the task outcome. When the reasoner calls \texttt{verify}, the task verifier therefore assesses the collected observations against the instruction and is the only component that can declare completion. If the evidence is insufficient, it reports what is missing to the reasoner through the context. Such failures also help EAM detect abnormal execution when it updates the graph after the task (\S\ref{sec:mem:refine}). Otherwise, it concludes the task in a task-specific manner, such as approaching the target object or answering a question from the collected observations.

\subsection{Context Management}
\label{sec:context}

In a long task, the reasoner decides from a context that records the panorama and frames of each movement, the verifiers' judgments, and frames read from EAM. This context consists largely of images and grows with every movement. Since the VLM processes all of it at each decision, each decision costs more as the task proceeds. Older history, however, differs from recent history in two ways. As a movement ages, the reasoner needs fewer of its details, and its record changes less often. \sys therefore compresses older movements to reduce what each decision processes, and places stable content at the front of the context to reuse the KV cache across decisions.

\textbf{Multi-modal compression.} The reasoner relies on recent movements to decide where to go next, which requires images, but on older movements mainly to recall where it has been, which text can convey. \sys therefore organizes the history into three tiers (Figure~\ref{fig:harness-context}). A recent movement keeps its final panorama and a few keyframes where the view changes most. As it ages, the harness replaces it with a log entry written from its execution record, recording the local goal, the actions, the outcome, and the verifier's feedback. When the log grows long, the VLM condenses its oldest entries into a summary of where the robot has been, what it has ruled out, and which leads remain. Any compressed movement can still be read back with its images through \texttt{read\_history}.

\textbf{Context layout.} Consecutive decisions share most of their context, and prefix caching reuses the KV cache up to the first changed position. \sys therefore orders the context from the most stable content to the most variable, namely the system prompt and tool definitions, the EAM graph, the instruction, the history from oldest to newest, and the current observation. As shown in Figure~\ref{fig:harness-context}, the record of a finished movement is appended after the existing history, so the next decision reuses the cache of all earlier content and prefills only the new record and observation. When the oldest recent movement is compressed into a log entry, the entry is appended after the existing log. The cache thus remains valid up to the end of the existing log, and only the few recent movements after it are prefilled again. The summary is rewritten only when the log grows long, so it rarely invalidates the cache.

\section{Implementation}
\label{sec:impl}

By default, the reasoner and the verifier of \sys use Gemini 4 Carbon~\cite{google2026gemini4carbon}, and the executor uses LightNav-0~\cite{wang2026lightnav}.
All models are used directly with their
public weights or services, without any training or fine-tuning. The semantic and visual
similarities in EAM are computed with WeMM-Embedding~\cite{zhou2026wemm}. To keep the comparison
across models fair, the prompt of each role is the same for all VLMs and is not adjusted
for any individual model.

The panorama that the reasoner sees at each decision
consists of 4 views, each with a horizontal field of view of 90$^\circ$. During a
movement, the progress verifier checks at most every 16 steps. When the associative graph is built, a
fragment is cut once its net turning angle reaches 60$^\circ$ and it contains at least 6
forward steps, or once it contains 12 forward steps in total. {When the graph is extended, the margin $\delta$ is set to 0.1.}

\begin{figure*}[t]
  \centering
  \includegraphics[width=0.9\linewidth]{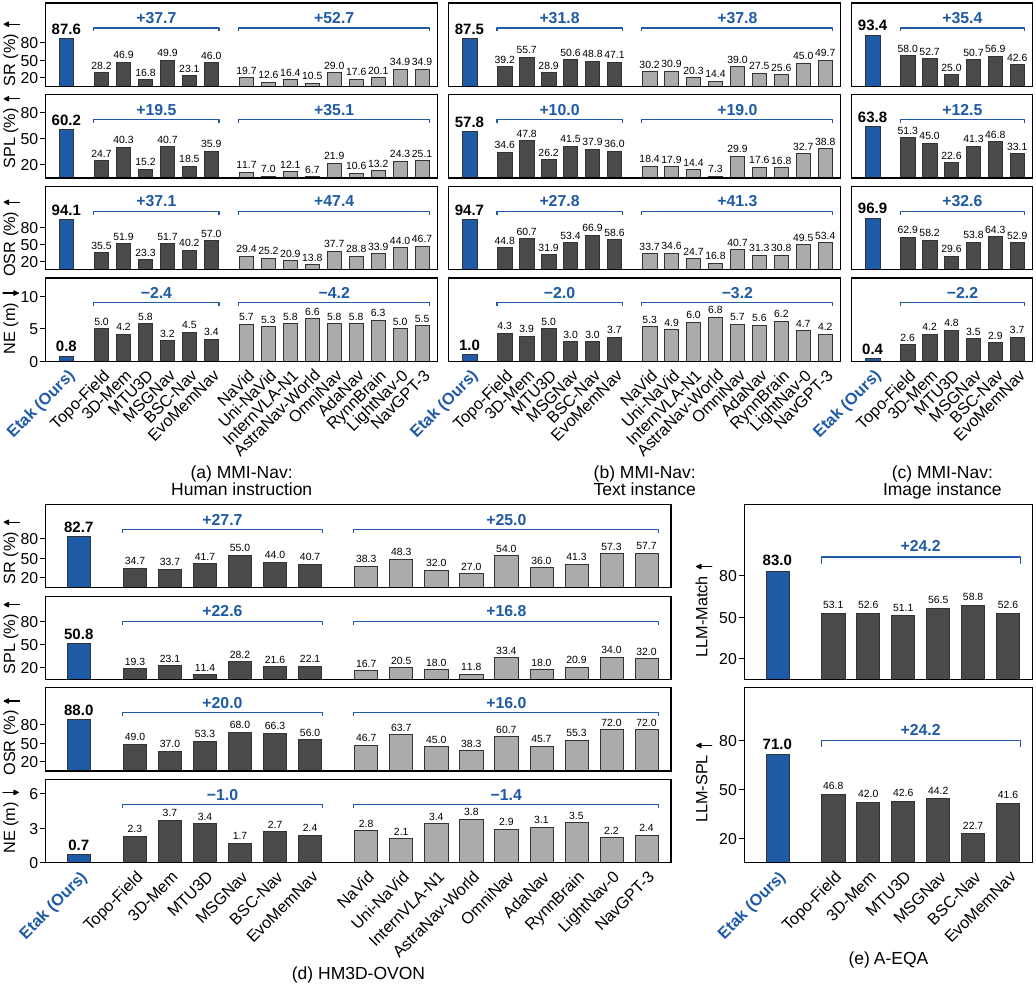}
  \caption{Main results on MMI-Nav, HM3D-OVON, and A-EQA.}
  \label{fig:main_results}
\end{figure*}

\section{Evaluation}
\label{sec:eval}

\subsection{Evaluation Settings}
\label{sec:eval:settings}

\subsubsection{Benchmarks}
We evaluate \sys on two public widely-used datasets and one dataset that we built, covering
open-vocabulary object navigation by category, embodied question answering, and
multi-modal instruction navigation.

\textbf{HM3D-OVON}~\cite{yokoyama2024ovon} is an open-vocabulary object navigation dataset that
covers 379 target categories. Given a category name, the robot must find any instance of
that category and actively stop near it. We use 300 tasks from the cleaned val-unseen
split~\cite{liu2026stopwatch}.

\textbf{A-EQA}~\cite{majumdar2024openeqa} is the active exploration task of OpenEQA.
Starting from a given position, the robot must explore scans of real indoor scenes from
HM3D on its own, collect observations, and answer open-ended questions in natural
language.

\textbf{\bench} is a multi-modal instruction navigation dataset that we built to evaluate
whether a robot can find a specified target from instructions of different forms. We
select scenes with high reconstruction quality from the HM3D validation split~\cite{ramakrishnan2021hm3d} and, through
manual checking, keep the object instances in them that are clearly visible and
reachable. This yields 465 target instances covering 144 object types. On this basis, we
construct three types of tasks. A text instance describes the appearance and
surroundings of the target instance, and an image instance gives a picture of it.
Finally, from these instances, we select those that are unlikely to cause ambiguity and
annotate them with instructions in the form of everyday human expression. Such
instructions mainly express a need, and most do not directly name the target object, for
example, ``The shower is ice cold. Is the hot water working?'' For each instruction, the
robot must find the target instance that meets the request. Unlike prior benchmarks, each task in \bench targets one specific instance, and the same instance is queried through diverse instruction forms: an image, a text description, and a human instruction that usually does not name the object.

Each episode in these benchmarks starts from a reset, which cannot reflect continuous operation in the same environment. We therefore select a few \bench{} target objects per scene and connect them with continuous navigation trajectories as history trajectories. These trajectories are available to both \sys{} and the map-based methods, which may further explore either offline or online. The trajectories are shared across all three benchmarks.

\subsubsection{Metrics}
For navigation tasks, we report success rate (SR), success weighted by path length (SPL)~\cite{anderson2018evaluation},
navigation error (NE), and oracle success rate (OSR). NE is the distance from the robot to
the target when it stops, and OSR is the fraction of tasks in which the robot comes within
the success range at some point along the way. A task succeeds only if the robot actively
stops and its stopping position is within the specified distance. On \bench, the geodesic
distance from the stopping position to the nearest target viewpoint must be less than
0.5\,m. On HM3D-OVON, we follow the official configuration and use a distance threshold of
0.25\,m. For A-EQA, we use LLM-Match from OpenEQA~\cite{majumdar2024openeqa} to judge whether an answer is correct:
each method first gives its own answer, and a large language model then scores this
answer from 1 to 5 based on the question and a human-annotated reference answer, where 1
means incorrect, 5 means correct, and intermediate scores indicate how close the answer is
to the reference. The scores are converted to percentages and averaged over all
questions. LLM-SPL further considers exploration efficiency: the score of each question is
multiplied by the ratio of the reference path length to the larger of the actual and
reference path lengths, and the results are then averaged. All our experiments are
conducted in the Habitat simulator~\cite{savva2019habitat}.

\subsection{Baselines}
\label{sec:eval:baselines}

We compare \sys with map-based methods and end-to-end VLN models. The map-based methods
include 3D-Mem~\cite{yang2025threedmem}, MSGNav~\cite{huang2025msgnav},
BSC-Nav~\cite{ruan2025bscnav}, EvoMemNav~\cite{ge2026evomemnav},
MTU3D~\cite{zhu2025mtu3d}, and Topo-Field~\cite{hou2024topofield}. The VLN models include
NaVid~\cite{zhang2024navid}, Uni-NaVid~\cite{zhang2025uninavid},
AdaNav~\cite{ding2026adanav}, AstraNav-World~\cite{chen2025astranavworld},
OmniNav~\cite{xue2026omninav}, InternVLA-N1~\cite{internvlan1team2025internvlan1},
RynnBrain~\cite{dang2026rynnbrain},
NavGPT-3~\cite{zhou2026navgpt3}, and LightNav-0~\cite{wang2026lightnav}. While preserving
the original implementation of each method as much as possible, we adapt the methods to
the corresponding datasets for evaluation.

\begin{figure}[t]
\centering
\includegraphics[width=\columnwidth]{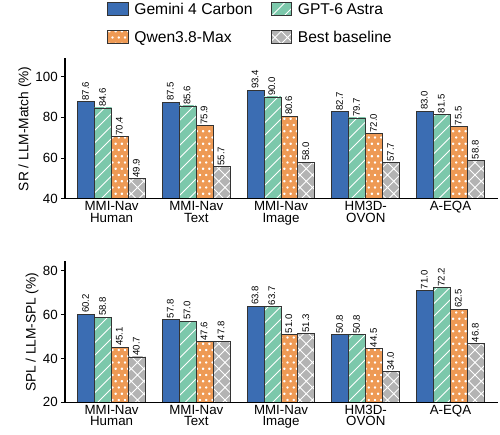}
\caption{\sys performance with different reasoners.}
\label{fig:vlm_ablation}
\end{figure}

\subsection{Main Results}
\label{sec:eval:main}

Figure~\ref{fig:main_results} compares \sys with the baselines on the three benchmarks. \sys outperforms all baselines on every metric across the three benchmarks. On \bench, \sys achieves an SR of 87.6\%, 87.5\%, and 93.4\% on human instructions, text instances, and image instances, exceeding the strongest baseline by 37.7, 31.8, and 35.4 percentage points, and improves SPL by 19.5, 10.0, and 12.5 points, respectively. On HM3D-OVON, \sys achieves an SR of 82.7\% and an SPL of 50.8\%, 25.0 and 16.8 points higher than the strongest baseline. On A-EQA, \sys achieves an LLM-Match of 83.0\% and an LLM-SPL of 71.0\%, both 24.2 points higher than the strongest baseline.

The results reflect two limitations of map-based methods discussed in \S\ref{sec:bg:map}. First, what a map records does not necessarily match what a task requires. Whether built in advance or online during exploration, these maps store observations in a predefined form, and a task is resolved by matching it against the map. The three task types of \bench move progressively further from what the map represents: an image instance shows the target directly, a text instance describes it in words, and a human instruction conveys only a need and seldom names the target. The SR of Topo-Field accordingly decreases from 58.0\% to 39.2\% and then to 28.2\%, and that of BSC-Nav from 56.9\% to 48.8\% and then to 23.1\%. Second, these methods mostly center on selecting a target location from the map and largely treat reaching it as completion, so the task tends to run open-loop, and an incorrect selection is difficult to detect or correct along the way. As a result, the NE of map-based methods on \bench reaches 2.6--5.8\,m. Even when the robot passes near the target, the task does not necessarily succeed: on human instructions, BSC-Nav has an OSR of 40.2\% but an SR of only 23.1\%. In contrast, \sys avoids this through its harness for agentic navigation described in \S\ref{sec:design}: its NE on \bench stays within 0.4--1.0\,m, and its SR is within 3.5--7.2 points of its OSR.

The VLN models exhibit a different pattern, which reflects their dependence on training data discussed in \S\ref{sec:bg:vln}. On HM3D-OVON, where the target is given as a category name, a form common in existing navigation datasets, NavGPT-3 and LightNav-0 are the two strongest baselines, with an SR of 57.7\% and 57.3\%, respectively. On \bench, however, the strongest VLN model reaches an SR of 49.7\% on text instances, below the 55.7\% of the strongest map-based method, and all VLN models have an SR below 35\% on human instructions. Most of their failures occur without the robot ever reaching the vicinity of the target: on human instructions, the OSR of VLN models is only 13.8--46.7\%, compared with 94.1\% for \sys. Without knowledge of the specific environment, a VLN model can only search for the target from scratch, and a long search compounds the difficulty of long-horizon navigation.

\subsection{Impact of the Reasoner}
\label{sec:eval:reasoner}

The reasoner of \sys can be any general-purpose VLM. To examine how the reasoner affects the system, we keep the rest of the harness unchanged and replace Gemini 4 Carbon with GPT-6 Astra and Qwen3.8-Max, respectively. Figure~\ref{fig:vlm_ablation} shows the results. The capability of the reasoner directly determines the performance of the system: Gemini 4 Carbon and GPT-6 Astra perform comparably, with SR differing by at most 3.4 percentage points, whereas Qwen3.8-Max trails Gemini 4 Carbon by 7.5 to 17.2 points. The gap is largest on human instructions, because a human instruction expresses a need without naming the target, and the reasoner must first infer what to look for, the step that relies most on its reasoning ability.

\begin{figure}[t]
\centering
\includegraphics[width=\columnwidth]{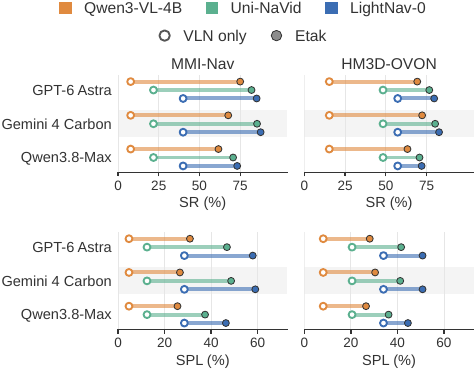}
\caption{SR and SPL of each executor running alone and within \sys under three reasoners.}
\label{fig:executor_ablation}
\vspace{-1em}
\end{figure}

\begin{figure}[t]
\centering
\includegraphics[width=\columnwidth]{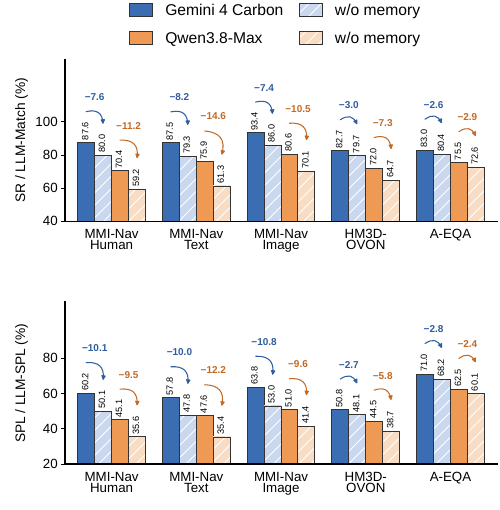}
\caption{\sys's performance w/wo memory.}
\label{fig:memory_ablation}
\end{figure}

Even with the weakest reasoner, Qwen3.8-Max, \sys still outperforms all baselines by a large margin in success rate. On \bench, it achieves an SR of 70.4\%, 75.9\%, and 80.6\% on human instructions, text instances, and image instances, 20.5, 20.2, and 22.6 points higher than the strongest baseline, respectively. It achieves an SR of 72.0\% on HM3D-OVON, 14.3 points higher, and an LLM-Match of 75.5\% on A-EQA, 16.7 points higher. The advantage in path efficiency is smaller: its SPL is 4.4, 10.5, and 15.7 points higher on human instructions, HM3D-OVON, and A-EQA, respectively, and comparable to the strongest baseline on text and image instances. The two baselines in question, 3D-Mem and Topo-Field, move to the selected point along a shortest path computed on the simulator's navigation mesh in our evaluation, which favors SPL. In contrast, \sys does not plan paths on the navigation mesh, and its reasoner decides subgoals step by step, so its path may include detours. The improvement over existing methods therefore comes mainly from our harness for agentic navigation rather than from a particular VLM, and \sys can benefit directly from future advances in VLMs without any retraining.

\subsection{Impact of the Executor}
\label{sec:eval:executor}

The executor of \sys can be any navigation model. Besides the default LightNav-0, we test Uni-NaVid and Qwen3-VL-4B-Instruct~\cite{bai2025qwen3vl}, the general-purpose VLM from which LightNav-0 is trained~\cite{wang2026lightnav}, used directly as an executor without any navigation training. Figure~\ref{fig:executor_ablation} compares each executor running alone with the same executor inside \sys under three reasoners. On \bench, we report the average over human instructions and text instances. The harness substantially raises the performance ceiling of every executor. With GPT-6 Astra as the reasoner, the SR on \bench rises from 40.0\% to 85.1\% for LightNav-0 and from 21.8\% to 82.0\% for Uni-NaVid. Even Qwen3-VL-4B, which has never been trained for navigation and reaches an SR of only 7.8\% on \bench and 15.3\% on HM3D-OVON on its own, achieves 75.0\% and 69.3\% within \sys. The reasoner decides where to go and when the task is complete, so the executor only needs to reach each nearby subgoal.

However, the executors differ greatly in path efficiency. Replacing LightNav-0 with Qwen3-VL-4B lowers the SR on \bench by 10.1 to 19.9 points across the three reasoners, but cuts the SPL almost in half, from 57.9\%, 59.0\%, and 46.4\% to 30.9\%, 26.6\%, and 25.5\%, and HM3D-OVON shows the same pattern. A reliable VLN executor follows the local subgoals issued by the reasoner more closely, reaching each one with fewer detours and fewer corrective subgoals, which makes the whole system more efficient.

\subsection{Impact of Memory}
\label{sec:eval:memory}

\begin{table}[t]
\caption{Performance of \sys with the hierarchical verification and with the task verifier only.}
\label{tab:verifier_ablation}
\centering
\footnotesize
\begin{tabular*}{\columnwidth}{@{}l@{\extracolsep{\fill}}lcccc@{\hspace{12pt}}}
\toprule[1.5pt]
Executor & Setting & SR & SPL & Steps & Path (m) \\
\midrule
\multirow{2}{*}{LightNav-0} & Full & 86.9 & 58.9 & 91.6 & 9.94 \\
 & Task only & 85.6\rlap{$_{\textcolor{red}{-1.3}}$} & 51.0\rlap{$_{\textcolor{red}{-7.9}}$} & 117.9\rlap{$_{\textcolor{red}{\times 1.29}}$} & 12.93\rlap{$_{\textcolor{red}{+2.99}}$} \\
\midrule
\multirow{2}{*}{Uni-NaVid} & Full & 84.4 & 47.6 & 112.5 & 12.98 \\
 & Task only & 59.6\rlap{$_{\textcolor{red}{-24.8}}$} & 25.7\rlap{$_{\textcolor{red}{-21.9}}$} & 223.0\rlap{$_{\textcolor{red}{\times 1.98}}$} & 16.33\rlap{$_{\textcolor{red}{+3.35}}$} \\
\bottomrule[1.5pt]
\end{tabular*}
\end{table}

To examine the role of EAM, we remove the memory and keep only the harness, with all other settings unchanged. Figure~\ref{fig:memory_ablation} shows the results. Without memory, the success rate drops on every benchmark, and the drop differs between the two reasoners: on \bench, 7.4 to 8.2 points for Gemini 4 Carbon but 10.5 to 14.6 points for Qwen3.8-Max. A stronger reasoner can partly make up for the missing memory with its own reasoning ability, while a weaker one depends more on EAM. Memory also improves path efficiency. On \bench, the SPL drops by 9.5 to 12.2 points without memory. The spatial prior that EAM provides helps the reasoner plan better and reduces unnecessary exploration.

Even without memory, \sys still outperforms the strongest baseline on every benchmark. On \bench, HM3D-OVON, and A-EQA, it leads by 23.6 to 30.1, 22.0, and 21.6 points with Gemini 4 Carbon, and by 5.6 to 12.1, 7.0, and 13.8 points with Qwen3.8-Max. This shows that the harness itself also plays an important role.

\subsection{Impact of Verification}
\label{sec:eval:verifier}

To verify the effectiveness of the verifiers, we try navigating with only the task verifier, removing the motion verifier and the progress verifier. The experiments run on 450 tasks of \bench, 150 for each instruction type (Table~\ref{tab:verifier_ablation}). With the stronger executor LightNav-0, the overall SR drops only slightly (86.9 vs. 85.6), but the SPL drops markedly, from 58.9 to 51.0. Without the progress verifier, no one ends a movement when its local goal is reached, so the executor overruns each local goal before it stops by itself: a task takes 26 more steps on average (117.9 vs. 91.6) and a longer path (12.93 vs. 9.94 m). The robot still reaches the target, but along a longer route. Uni-NaVid is affected much more: SR falls from 84.4 to 59.6 and SPL from 47.6 to 25.7. It rarely knows when to stop. In the full system, most of its movements are ended by the progress verifier or the motion verifier; without them, more than half run until the step allowance is used up. The number of steps per task doubles (223.0 vs. 112.5) and the path grows from 12.98 to 16.33 m.

These results reflect the philosophy behind the hierarchical verification (\S\ref{sec:verify}): a verifier call is cheap compared with the error it prevents. The motion verifier uses only rules, and the progress verifier needs only a few VLM calls per task. In return, a movement that has reached its local goal, or has lost it, is ended where the error arises, instead of costing extra steps and path or, for a weak executor, the task itself.

\begin{table}[t]
\caption{Memory construction time per scene.}
\label{tab:build_time}
\centering
\scriptsize
\setlength{\tabcolsep}{4pt}
\begin{tabular*}{\columnwidth}{@{}l@{\extracolsep{\fill}}cccccc@{}}
\toprule[1.5pt]
Method & Topo-Field & MSGNav & 3D-Mem & EvoMemNav & BSC-Nav & \textbf{\sys} \\
\midrule
Time (min) & 5.30 & 5.21 & 4.78 & 2.74 & 2.73 & \textbf{2.45} \\
\bottomrule[1.5pt]
\end{tabular*}
\end{table}

\begin{figure}[t]
\centering
\includegraphics[width=0.49\columnwidth]{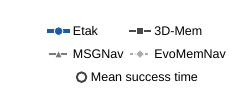}\hfill
\includegraphics[width=0.49\columnwidth]{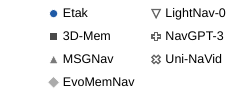}\\[-0.5pt]
\includegraphics[width=0.49\columnwidth]{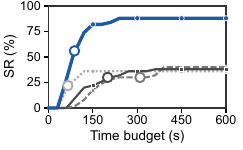}\hfill
\includegraphics[width=0.49\columnwidth]{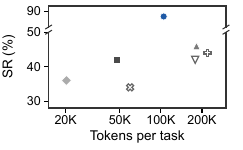}
\caption{SR versus time budget (left) and SR versus tokens per task (right) in navigation.}
\label{fig:efficiency}
\end{figure}

\subsection{Overhead Analysis}
\label{sec:overhead}

We take the memory-construction stage of each method and measure its running time on 10 scenes.
All measurements run on a single NVIDIA RTX 4090 GPU.
For a fair comparison, all methods take the same set of trajectories as input.
Table~\ref{tab:build_time} reports the average time per scene.
\sys builds its memory in 2.45 min, the shortest among all methods, and about half the time of 3D-Mem, MSGNav, and Topo-Field.
The difference comes from how the memory is built.
Map-based methods run a predefined perception pipeline on every frame of the trajectory, such as open-vocabulary detection and instance segmentation.
They then back-project the results into 3D and merge them into a global map frame by frame, and some methods even train a dedicated model, such as a feature field, on top of the map.
The cost of these steps grows with the number of frames.

We then run the methods on 200 randomly sampled \bench tasks.
For a fair comparison, all methods that query a VLM use GPT-6 Astra.
Figure~\ref{fig:efficiency} (left) shows SR under a time budget, where a task counts as solved only if the agent succeeds within the budget.
From 60~s onward, \sys achieves the highest SR under every budget.
It reaches 56\% SR within 90~s and 82\% within 150~s, whereas the best baseline reaches 28\% and 36\% under the same budgets.
With a budget of 600~s, \sys reaches 88\% SR, while the baselines remain between 36\% and 40\%.
On the tasks it solves, \sys takes 87~s on average, less than half of 3D-Mem (200~s) and less than a third of MSGNav (309~s).
Figure~\ref{fig:efficiency} (right) plots SR against the tokens consumed per task.
\sys uses 105K tokens per task, fewer than MSGNav (182K), LightNav-0 (178K), and NavGPT-3 (219K).
3D-Mem, Uni-NaVid, and EvoMemNav consume fewer tokens, but none of them exceeds 42\% SR.
Overall, \sys reaches 88\% SR at a moderate token cost, at least 42 points higher than any baseline.

\section{Conclusion}
\label{sec:conclusion}
This paper presents \sys, a general embodied navigation system that combines an off-the-shelf VLM and an off-the-shelf VLN model without training either. \sys introduces two designs. Evolving Associative Memory (EAM) keeps the robot's raw trajectories, associates their fragments by semantic region to infer routes never traveled in full, and evolves as each task confirms or corrects these associations. The agentic navigation harness lets the VLM supervise the whole task while the VLN model executes local goals, and multi-level verification catches errors during execution. We also propose \bench, a benchmark that queries the same target instance through image, text, and human instructions. Extensive experiments on HM3D-OVON, A-EQA, and \bench show that \sys outperforms 15 state-of-the-art map-based methods and VLN models on every metric. We believe that coupling an evolving memory with an agentic harness offers a path for embodied agents to benefit directly from advances in foundation models.

\bibliographystyle{ACM-Reference-Format}
\bibliography{refs}

@article{anderson2018evaluation,
  author  = {Peter Anderson and Angel Chang and Devendra Singh Chaplot and Alexey Dosovitskiy and Saurabh Gupta and Vladlen Koltun and Jana Kosecka and Jitendra Malik and Roozbeh Mottaghi and Manolis Savva and Amir R. Zamir},
  title   = {On Evaluation of Embodied Navigation Agents},
  journal = {arXiv preprint arXiv:1807.06757},
  year    = {2018}
}

@article{deitke2022retrospectives,
  author  = {Matt Deitke and Dhruv Batra and Yonatan Bisk and others},
  title   = {Retrospectives on the Embodied {AI} Workshop},
  journal = {arXiv preprint arXiv:2210.06849},
  year    = {2022}
}

@inproceedings{hess2016cartographer,
  author    = {Hess, Wolfgang and Kohler, Damon and Rapp, Holger and Andor, Daniel},
  title     = {Real-Time Loop Closure in {2D} {LIDAR} {SLAM}},
  booktitle = {IEEE International Conference on Robotics and Automation (ICRA)},
  year      = {2016},
  doi       = {10.1109/ICRA.2016.7487258},
  pages     = {1271--1278}
}

@article{murartal2017orbslam2,
  author  = {Mur-Artal, Ra{\'u}l and Tard{\'o}s, Juan D.},
  title   = {{ORB-SLAM2}: An Open-Source {SLAM} System for Monocular, Stereo, and {RGB-D} Cameras},
  journal = {IEEE Transactions on Robotics},
  volume  = {33},
  number  = {5},
  year    = {2017},
  doi     = {10.1109/TRO.2017.2705103},
  pages   = {1255--1262}
}

@article{fox1997dwa,
  author  = {Fox, Dieter and Burgard, Wolfram and Thrun, Sebastian},
  title   = {The Dynamic Window Approach to Collision Avoidance},
  journal = {IEEE Robotics \& Automation Magazine},
  volume  = {4},
  number  = {1},
  year    = {1997},
  doi     = {10.1109/100.580977},
  pages   = {23--33}
}

@inproceedings{macenski2020marathon2,
  author    = {Macenski, Steve and Mart{\'i}n, Francisco and White, Ruffin and Clavero, Jonatan Gin{\'e}s},
  title     = {The Marathon 2: A Navigation System},
  booktitle = {IEEE/RSJ International Conference on Intelligent Robots and Systems (IROS)},
  year      = {2020},
  doi       = {10.1109/IROS45743.2020.9341207},
  pages     = {2718--2725}
}

@inproceedings{chaplot2020semexp,
  author    = {Chaplot, Devendra Singh and Gandhi, Dhiraj Prakashchand and Gupta, Abhinav and Salakhutdinov, Ruslan},
  title     = {Object Goal Navigation using Goal-Oriented Semantic Exploration},
  booktitle = {Advances in Neural Information Processing Systems (NeurIPS)},
  year      = {2020},
  volume    = {33}
}

@inproceedings{huang2023vlmaps,
  author    = {Huang, Chenguang and Mees, Oier and Zeng, Andy and Burgard, Wolfram},
  title     = {Visual Language Maps for Robot Navigation},
  booktitle = {IEEE International Conference on Robotics and Automation (ICRA)},
  year      = {2023},
  doi       = {10.1109/ICRA48891.2023.10160969},
  pages     = {10608--10615}
}

@inproceedings{jatavallabhula2023conceptfusion,
  author    = {Krishna Murthy Jatavallabhula and Alihusein Kuwajerwala and Qiao Gu and Mohd Omama and Ganesh Iyer and Soroush Saryazdi and Tao Chen and Alaa Maalouf and Shuang Li and Nikhil Varma Keetha and Ayush Tewari and Joshua Tenenbaum and Celso de Melo and Madhava Krishna and Liam Paull and Florian Shkurti and Antonio Torralba},
  title     = {{ConceptFusion}: Open-set Multimodal {3D} Mapping},
  booktitle = {Robotics: Science and Systems (RSS)},
  year      = {2023},
  doi       = {10.15607/RSS.2023.XIX.066}
}

@inproceedings{gu2024conceptgraphs,
  author    = {Qiao Gu and Alihusein Kuwajerwala and Sacha Morin and Krishna Murthy Jatavallabhula and Bipasha Sen and Aditya Agarwal and Corban Rivera and William Paul and Kirsty Ellis and Rama Chellappa and Chuang Gan and Celso Miguel de Melo and Joshua B. Tenenbaum and Antonio Torralba and Florian Shkurti and Liam Paull},
  title     = {{ConceptGraphs}: Open-Vocabulary {3D} Scene Graphs for Perception and Planning},
  booktitle = {IEEE International Conference on Robotics and Automation (ICRA)},
  year      = {2024},
  doi       = {10.1109/ICRA57147.2024.10610243},
  pages     = {5021--5028}
}

@inproceedings{gadre2023cows,
  author    = {Gadre, Samir Yitzhak and Wortsman, Mitchell and Ilharco, Gabriel and Schmidt, Ludwig and Song, Shuran},
  title     = {{CoWs} on Pasture: Baselines and Benchmarks for Language-Driven Zero-Shot Object Navigation},
  booktitle = {IEEE/CVF Conference on Computer Vision and Pattern Recognition (CVPR)},
  year      = {2023},
  pages     = {23171--23181}
}

@inproceedings{zhou2023esc,
  author    = {Zhou, Kaiwen and Zheng, Kaizhi and Pryor, Connor and Shen, Yilin and Jin, Hongxia and Getoor, Lise and Wang, Xin Eric},
  title     = {{ESC}: Exploration with Soft Commonsense Constraints for Zero-shot Object Navigation},
  booktitle = {International Conference on Machine Learning (ICML)},
  year      = {2023},
  pages     = {42829--42842},
  volume    = {202},
  publisher = {PMLR}
}

@inproceedings{yokoyama2024vlfm,
  author    = {Yokoyama, Naoki and Ha, Sehoon and Batra, Dhruv and Wang, Jiuguang and Bucher, Bernadette},
  title     = {{VLFM}: Vision-Language Frontier Maps for Zero-Shot Semantic Navigation},
  booktitle = {IEEE International Conference on Robotics and Automation (ICRA)},
  year      = {2024},
  doi       = {10.1109/ICRA57147.2024.10610712}
}

@inproceedings{shah2022lmnav,
  author    = {Shah, Dhruv and Osi{\'n}ski, B{\l}a{\.z}ej and Ichter, Brian and Levine, Sergey},
  title     = {{LM-Nav}: Robotic Navigation with Large Pre-Trained Models of Language, Vision, and Action},
  booktitle = {Conference on Robot Learning (CoRL)},
  year      = {2023},
  volume    = {205},
  pages     = {492--504},
  publisher = {PMLR}
}

@inproceedings{rana2023sayplan,
  author    = {Rana, Krishan and Haviland, Jesse and Garg, Sourav and Abou-Chakra, Jad and Reid, Ian and Suenderhauf, Niko},
  title     = {{SayPlan}: Grounding Large Language Models using {3D} Scene Graphs for Scalable Robot Task Planning},
  booktitle = {Conference on Robot Learning (CoRL)},
  year      = {2023},
  pages     = {23--72},
  volume    = {229},
  publisher = {PMLR}
}

@inproceedings{yin2024sgnav,
  author    = {Hang Yin and Xiuwei Xu and Zhenyu Wu and Jie Zhou and Jiwen Lu},
  title     = {{SG-Nav}: Online {3D} Scene Graph Prompting for {LLM}-based Zero-shot Object Navigation},
  booktitle = {Advances in Neural Information Processing Systems (NeurIPS)},
  year      = {2024},
  volume    = {37},
  pages     = {5285--5307}
}

@inproceedings{xu2024mobilityvla,
  author    = {Xu, Zhuo and Chiang, Hao-Tien Lewis and Fu, Zipeng and Jacob, Mithun George and Zhang, Tingnan and Lee, Tsang-Wei Edward and Yu, Wenhao and Schenck, Connor and Rendleman, David and Shah, Dhruv and Xia, Fei and Hsu, Jasmine and Hoech, Jonathan and Florence, Pete and Kirmani, Sean and Singh, Sumeet and Sindhwani, Vikas and Parada, Carolina and Finn, Chelsea and Xu, Peng and Levine, Sergey and Tan, Jie},
  title     = {Mobility {VLA}: Multimodal Instruction Navigation with Long-Context {VLMs} and Topological Graphs},
  booktitle = {Conference on Robot Learning (CoRL)},
  year      = {2025},
  pages     = {3866--3887},
  volume    = {270},
  publisher = {PMLR}
}

@inproceedings{anderson2018r2r,
  author    = {Anderson, Peter and Wu, Qi and Teney, Damien and Bruce, Jake and Johnson, Mark and Sünderhauf, Niko and Reid, Ian and Gould, Stephen and van den Hengel, Anton},
  title     = {Vision-and-Language Navigation: Interpreting Visually-Grounded Navigation Instructions in Real Environments},
  booktitle = {IEEE/CVF Conference on Computer Vision and Pattern Recognition (CVPR)},
  year      = {2018},
  pages     = {3674--3683}
}

@inproceedings{zhou2024navgpt,
  author    = {Zhou, Gengze and Hong, Yicong and Wu, Qi},
  title     = {{NavGPT}: Explicit Reasoning in Vision-and-Language Navigation with Large Language Models},
  booktitle = {AAAI Conference on Artificial Intelligence (AAAI)},
  year      = {2024}
}

@inproceedings{krantz2020vlnce,
  author    = {Krantz, Jacob and Wijmans, Erik and Majumdar, Arjun and Batra, Dhruv and Lee, Stefan},
  title     = {Beyond the Nav-Graph: Vision-and-Language Navigation in Continuous Environments},
  booktitle = {European Conference on Computer Vision (ECCV)},
  year      = {2020},
  pages     = {104--120},
  publisher = {Springer}
}

@inproceedings{zhang2024navid,
  author    = {Jiazhao Zhang and Kunyu Wang and Rongtao Xu and Gengze Zhou and Yicong Hong and Xiaomeng Fang and Qi Wu and Zhizheng Zhang and He Wang},
  title     = {{NaVid}: Video-based {VLM} Plans the Next Step for Vision-and-Language Navigation},
  booktitle = {Robotics: Science and Systems (RSS)},
  year      = {2024},
  doi       = {10.15607/RSS.2024.XX.079}
}

@inproceedings{zhang2025uninavid,
  author    = {Jiazhao Zhang and Kunyu Wang and Shaoan Wang and Minghan Li and Haoran Liu and Songlin Wei and Zhongyuan Wang and Zhizheng Zhang and He Wang},
  title     = {{Uni-NaVid}: A Video-based Vision-Language-Action Model for Unifying Embodied Navigation Tasks},
  booktitle = {Robotics: Science and Systems (RSS)},
  year      = {2025},
  doi       = {10.15607/RSS.2025.XXI.013}
}

@inproceedings{cheng2025navila,
  author    = {An-Chieh Cheng and Yandong Ji and Zhaojing Yang and Zaitian Gongye and Xueyan Zou and Jan Kautz and Erdem Biyik and Hongxu Yin and Sifei Liu and Xiaolong Wang},
  title     = {{NaVILA}: Legged Robot Vision-Language-Action Model for Navigation},
  booktitle = {Robotics: Science and Systems (RSS)},
  year      = {2025},
  doi       = {10.15607/RSS.2025.XXI.018}
}

@inproceedings{wei2025streamvln,
  author    = {Meng Wei and Chenyang Wan and Xiqian Yu and Tai Wang and Yuqiang Yang and Xiaohan Mao and Chenming Zhu and Wenzhe Cai and Hanqing Wang and Yilun Chen and Xihui Liu and Jiangmiao Pang},
  title     = {{StreamVLN}: Streaming Vision-and-Language Navigation via {SlowFast} Context Modeling},
  booktitle = {IEEE International Conference on Robotics and Automation (ICRA)},
  year      = {2026}
}

@inproceedings{wei2026dualvln,
  author    = {Meng Wei and Chenyang Wan and Jiaqi Peng and Xiqian Yu and Yuqiang Yang and Delin Feng and Wenzhe Cai and Chenming Zhu and Tai Wang and Jiangmiao Pang and Xihui Liu},
  title     = {Ground Slow, Move Fast: A Dual-System Foundation Model for Generalizable Vision-and-Language Navigation},
  booktitle = {International Conference on Learning Representations (ICLR)},
  year      = {2026},
  note      = {arXiv:2512.08186}
}

@inproceedings{yang2025threedmem,
  author    = {Yang, Yuncong and Yang, Han and Zhou, Jiachen and Chen, Peihao and Zhang, Hongxin and Du, Yilun and Gan, Chuang},
  title     = {{3D-Mem}: {3D} Scene Memory for Embodied Exploration and Reasoning},
  booktitle = {IEEE/CVF Conference on Computer Vision and Pattern Recognition (CVPR)},
  year      = {2025},
  pages     = {17294--17303}
}

@inproceedings{zhu2025mtu3d,
  author    = {Zhu, Ziyu and Wang, Xilin and Li, Yixuan and Zhang, Zhuofan and Ma, Xiaojian and Chen, Yixin and Jia, Baoxiong and Liang, Wei and Yu, Qian and Deng, Zhidong and Huang, Siyuan and Li, Qing},
  title     = {Move to Understand a {3D} Scene: Bridging Visual Grounding and Exploration for Efficient and Versatile Embodied Navigation},
  booktitle = {IEEE/CVF International Conference on Computer Vision (ICCV)},
  year      = {2025},
  pages     = {8120--8132}
}

@article{ruan2025bscnav,
  author    = {Ruan, Shouwei and Wang, Liyuan and Kang, Caixin and Zhu, Qihui and Liu, Songming and Wei, Xingxing and Su, Hang},
  title     = {Brain-Inspired Spatial Intelligence for Embodied Agents},
  journal   = {Nature Communications},
  year      = {2026},
  doi       = {10.1038/s41467-026-74358-5},
  volume    = {17},
  articleno = {8061}
}

@inproceedings{huang2025msgnav,
  author    = {Huang, Xun and Zhao, Shijia and Wang, Yunxiang and Lu, Xin and Zhang, Wanfa and Qu, Rongsheng and Li, Weixin and Wang, Yunhong and Wen, Chenglu},
  title     = {{MSGNav}: Unleashing the Power of Multi-modal {3D} Scene Graph for Zero-Shot Embodied Navigation},
  booktitle = {IEEE/CVF Conference on Computer Vision and Pattern Recognition (CVPR)},
  year      = {2026},
  pages     = {37154--37163}
}

@article{hou2024topofield,
  author  = {Hou, Jiawei and Guan, Wenhao and Liang, Longfei and Feng, Jianfeng and Xue, Xiangyang and Zeng, Taiping},
  title   = {{Topo-Field}: Topometric Mapping with Brain-Inspired Hierarchical Layout-Object-Position Fields},
  journal = {IEEE Robotics and Automation Letters},
  year    = {2025},
  volume  = {10},
  number  = {6},
  pages   = {5385--5392},
  doi     = {10.1109/LRA.2025.3559836}
}

@inproceedings{zeng2026janusvln,
  author    = {Zeng, Shuang and Qi, Dekang and Chang, Xinyuan and Xiong, Feng and Xie, Shichao and Wu, Xiaolong and Liang, Shiyi and Xu, Mu and Wei, Xing and Guo, Ning},
  title     = {{JanusVLN}: Decoupling Semantics and Spatiality with Dual Implicit Memory for Vision-Language Navigation},
  booktitle = {International Conference on Learning Representations (ICLR)},
  year      = {2026}
}

@inproceedings{ding2026adanav,
  author    = {Ding, Xin and Wei, Jianyu and Yang, Yifan and Jiang, Shiqi and Zhang, Qianxi and Wu, Hao and Jia, Fucheng and Mi, Liang and Yan, Yuxuan and Wang, Weijun and Liu, Yunxin and Chen, Zhibo and Cao, Ting},
  title     = {{AdaNav}: Adaptive Reasoning with Uncertainty for Vision-Language Navigation},
  booktitle = {International Conference on Machine Learning (ICML)},
  year      = {2026},
  pages     = {25205--25221},
  volume    = {306},
  publisher = {PMLR}
}

@article{chen2025astranavworld,
  author  = {Chen, Jintao and Hu, Junjun and Bai, Haochen and Luo, Minghua and Xue, Xinda and Ren, Botao and Bai, Chengyu and Xie, Shichao and Chen, Ziyi and Liu, Fei and Chu, Zedong and Wu, Xiaolong and Xu, Mu and Zhang, Shanghang},
  title   = {{AstraNav-World}: World Model for Foresight Control and Consistency},
  journal = {arXiv preprint arXiv:2512.21714},
  year    = {2025}
}

@inproceedings{zhang2026navfom,
  author    = {Zhang, Jiazhao and Li, Anqi and Qi, Yunpeng and Li, Minghan and Liu, Jiahang and Wang, Shaoan and Liu, Haoran and Zhou, Gengze and Wu, Yuze and Li, Xingxing and Fan, Yuxin and Li, Wenjun and Chen, Zhibo and Gao, Fei and Wu, Qi and Zhang, Zhizheng and Wang, He},
  title     = {Embodied Navigation Foundation Model},
  booktitle = {International Conference on Learning Representations (ICLR)},
  year      = {2026}
}

@inproceedings{xue2026omninav,
  author    = {Xue, Xinda and Hu, Junjun and Luo, Minghua and Xie, Shichao and Chen, Jintao and Xie, Zixun and Quan, Kuichen and Guo, Wei and Xu, Mu and Chu, Zedong},
  title     = {{OmniNav}: A Unified Framework for Prospective Exploration and Visual-Language Navigation},
  booktitle = {International Conference on Learning Representations (ICLR)},
  year      = {2026}
}

@article{wang2026lightnav,
  author  = {Wang, Shaoan and Luo, Aocheng and Huang, Fei and Xu, Jingyi and Wang, Xiaoyang and Wang, Yueyu and Ma, Qianli and Yang, Fan and Mei, Ran and Wei, Jia and Hu, Jiangpeng and Liu, Xuhao and Chen, Hongming and Shao, Yuanbin and Lin, Yiyang and Li, Ziliang and Pan, Liang and Liu, Xinhang and Ma, Yuntao and Fan, Tingxiang},
  title   = {{LightNav-0}: Eliciting {VLM} Spatial Intelligence for Generalist Embodied Navigation},
  journal = {arXiv preprint arXiv:2608.30935},
  year    = {2026}
}

@inproceedings{cai2025navdp,
  author    = {Cai, Wenzhe and Peng, Jiaqi and Yang, Yuqiang and Zhang, Yujian and Wei, Meng and Wang, Hanqing and Chen, Yilun and Wang, Tai and Pang, Jiangmiao},
  title     = {{NavDP}: Learning Sim-to-Real Navigation Diffusion Policy with Privileged Information Guidance},
  year      = {2026},
  booktitle = {IEEE International Conference on Robotics and Automation (ICRA)},
  publisher = {IEEE},
  pages     = {5233--5240}
}

@inproceedings{xin2026agentvln,
  author    = {Zihao Xin and Wentong Li and Yixuan Jiang and Ziyuan Huang and Bin Wang and Piji Li and Jianke Zhu and Jie Qin and Shengjun Huang},
  title     = {{AgentVLN}: Towards Agentic Vision-and-Language Navigation},
  year      = {2026},
  booktitle = {European Conference on Computer Vision (ECCV)},
  pages     = {114--132},
  publisher = {Springer},
  doi       = {10.1007/978-3-032-37167-6_7}
}

@article{zhou2026navgpt3,
  author  = {Gengze Zhou and Yicong Hong and Jiazhao Zhang and Xunyi Zhao and Jian Zhou and Zixing Lei and Zun Wang and Chongyang Zhao and Xionghui Chen and Stephen Gould and Anton van den Hengel and Qi Wu},
  title   = {{NavGPT-3}: Harnessing Context in a Hierarchical Navigation Runtime},
  journal = {arXiv preprint arXiv:2610.10787},
  year    = {2026}
}

@article{chen2026harnessvln,
  author  = {Chen, Yang and Che, Lirong and Huang, Zhenyu and Fu, Wenbo and Wang, Chuang and Cao, Xu and Liu, Daqi and Yang, Yuzhe and Su, Jian and Guo, Lan-Zhe},
  title   = {{HarnessVLN}: Unifying Training-Free Embodied Navigation through an Agent Harness},
  journal = {arXiv preprint arXiv:2609.15195},
  year    = {2026}
}

@article{lei2026navmcp,
  author  = {Zixing Lei and Gengze Zhou and Xiong-Hui Chen and Jiazhao Zhang and Yiyang Huang and Hang Yin and Haoqi Yuan and Qi Wu and Weixin Li and Siheng Chen},
  title   = {Scaffolding Foundation Models into Physical-World Agents Pushes the Frontier of Long-Horizon Navigation},
  journal = {arXiv preprint arXiv:2608.30396},
  year    = {2026}
}

@article{shi2026navharness,
  author  = {Haoxiang Shi and Zaijing Li and Muhe Ding and Xiang Deng and Yaowei Wang and Liqiang Nie},
  title   = {{NavHarness}: Adaptive Goals for Agentic Vision-Language Navigation},
  journal = {arXiv preprint arXiv:2609.39915},
  year    = {2026}
}

@inproceedings{yang2025embodiedbench,
  author    = {Yang, Rui and Chen, Hanyang and Zhang, Junyu and Zhao, Mark and Qian, Cheng and Wang, Kangrui and Wang, Qineng and Koripella, Teja Venkat and Movahedi, Marziyeh and Li, Manling and Ji, Heng and Zhang, Huan and Zhang, Tong},
  title     = {{EmbodiedBench}: Comprehensive Benchmarking Multi-modal Large Language Models for Vision-Driven Embodied Agents},
  booktitle = {International Conference on Machine Learning (ICML)},
  year      = {2025},
  pages     = {70576--70631},
  volume    = {267},
  publisher = {PMLR}
}

@inproceedings{hancock2026vlm2vla,
  author    = {Hancock, Asher J. and Wu, Xindi and Zha, Lihan and Russakovsky, Olga and Majumdar, Anirudha},
  title     = {Actions as Language: Fine-Tuning {VLMs} into {VLAs} Without Catastrophic Forgetting},
  booktitle = {International Conference on Learning Representations (ICLR)},
  year      = {2026}
}

@inproceedings{yu2026twinbrainvla,
  author    = {Bin Yu and Shijie Lian and Xiaopeng Lin and Zhaolong Shen and Changti Wu and Yuzhuo Miao and Xinming Wang and Bailing Wang and Cong Huang and Kai Chen},
  title     = {{TwinBrainVLA}: Unleashing the Potential of Generalist {VLMs} for Embodied Tasks via Asymmetric Mixture-of-Transformers},
  year      = {2026},
  booktitle = {Findings of the Association for Computational Linguistics: EMNLP 2026},
  pages     = {4533--4552},
  doi       = {10.18653/2026.findings-emnlp.217},
  address   = {Budapest, Hungary},
  publisher = {Association for Computational Linguistics}
}

@inproceedings{ramakrishnan2021hm3d,
  author    = {Ramakrishnan, Santhosh K. and Gokaslan, Aaron and Wijmans, Erik and Maksymets, Oleksandr and Clegg, Alex and Turner, John and Undersander, Eric and Galuba, Wojciech and Westbury, Andrew and Chang, Angel X. and Savva, Manolis and Zhao, Yili and Batra, Dhruv},
  title     = {Habitat-Matterport {3D} Dataset ({HM3D}): 1000 Large-scale {3D} Environments for Embodied {AI}},
  booktitle = {Advances in Neural Information Processing Systems (NeurIPS) Datasets and Benchmarks Track},
  year      = {2021}
}

@inproceedings{krantz2023iin,
  author    = {Krantz, Jacob and Gervet, Theophile and Yadav, Karmesh and Wang, Austin and Paxton, Chris and Mottaghi, Roozbeh and Batra, Dhruv and Malik, Jitendra and Lee, Stefan and Chaplot, Devendra Singh},
  title     = {Navigating to Objects Specified by Images},
  booktitle = {IEEE/CVF International Conference on Computer Vision (ICCV)},
  year      = {2023},
  pages     = {10916--10925}
}

@inproceedings{khanna2024goatbench,
  author    = {Khanna, Mukul and Ramrakhya, Ram and Chhablani, Gunjan and Yenamandra, Sriram and Gervet, Theophile and Chang, Matthew and Kira, Zsolt and Chaplot, Devendra Singh and Batra, Dhruv and Mottaghi, Roozbeh},
  title     = {{GOAT-Bench}: A Benchmark for Multi-Modal Lifelong Navigation},
  booktitle = {IEEE/CVF Conference on Computer Vision and Pattern Recognition (CVPR)},
  pages     = {16373--16383},
  year      = {2024}
}

@inproceedings{majumdar2024openeqa,
  author    = {Majumdar, Arjun and Ajay, Anurag and Zhang, Xiaohan and Putta, Pranav and Yenamandra, Sriram and Henaff, Mikael and Silwal, Sneha and Mcvay, Paul and Maksymets, Oleksandr and Arnaud, Sergio and Yadav, Karmesh and Li, Qiyang and Newman, Ben and Sharma, Mohit and Berges, Vincent and Zhang, Shiqi and Agrawal, Pulkit and Bisk, Yonatan and Batra, Dhruv and Kalakrishnan, Mrinal and Meier, Franziska and Paxton, Chris and Sax, Alexander and Rajeswaran, Aravind},
  title     = {{OpenEQA}: Embodied Question Answering in the Era of Foundation Models},
  booktitle = {IEEE/CVF Conference on Computer Vision and Pattern Recognition (CVPR)},
  year      = {2024},
  pages     = {16488--16498}
}

@inproceedings{savinov2018sptm,
  author    = {Savinov, Nikolay and Dosovitskiy, Alexey and Koltun, Vladlen},
  title     = {Semi-parametric Topological Memory for Navigation},
  booktitle = {International Conference on Learning Representations (ICLR)},
  year      = {2018}
}

@inproceedings{chaplot2020nts,
  author    = {Chaplot, Devendra Singh and Salakhutdinov, Ruslan and Gupta, Abhinav and Gupta, Saurabh},
  title     = {Neural Topological {SLAM} for Visual Navigation},
  booktitle = {IEEE/CVF Conference on Computer Vision and Pattern Recognition (CVPR)},
  year      = {2020},
  pages     = {12875--12884}
}

@inproceedings{mccormac2017semanticfusion,
  author    = {McCormac, John and Handa, Ankur and Davison, Andrew and Leutenegger, Stefan},
  title     = {{SemanticFusion}: Dense {3D} Semantic Mapping with Convolutional Neural Networks},
  booktitle = {IEEE International Conference on Robotics and Automation (ICRA)},
  year      = {2017},
  pages     = {4628--4635},
  doi       = {10.1109/ICRA.2017.7989538}
}

@inproceedings{rosinol2019kimera,
  author    = {Rosinol, Antoni and Abate, Marcus and Chang, Yun and Carlone, Luca},
  title     = {Kimera: an Open-Source Library for Real-Time Metric-Semantic Localization and Mapping},
  booktitle = {IEEE International Conference on Robotics and Automation (ICRA)},
  year      = {2020},
  pages     = {1689--1696},
  doi       = {10.1109/ICRA40945.2020.9196885}
}

@inproceedings{hughes2022hydra,
  author    = {Hughes, Nathan and Chang, Yun and Carlone, Luca},
  title     = {Hydra: A Real-time Spatial Perception System for {3D} Scene Graph Construction and Optimization},
  booktitle = {Robotics: Science and Systems (RSS)},
  year      = {2022},
  doi       = {10.15607/RSS.2022.XVIII.050}
}

@inproceedings{werby2024hovsg,
  author    = {Werby, Abdelrhman and Huang, Chenguang and B{\"u}chner, Martin and Valada, Abhinav and Burgard, Wolfram},
  title     = {Hierarchical Open-Vocabulary {3D} Scene Graphs for Language-Grounded Robot Navigation},
  booktitle = {Robotics: Science and Systems (RSS)},
  year      = {2024},
  doi       = {10.15607/RSS.2024.XX.077}
}

@article{ge2026evomemnav,
  author  = {Ge, Zuhao and Jia, Xiaosong and Wu, Chao and Zhou, Yuchen and Wu, Zuxuan and Jiang, Yu-Gang},
  title   = {{EvoMemNav}: Efficient Self-Evolving Fine-Grained Memory for Zero-Shot Embodied Navigation},
  journal = {arXiv preprint arXiv:2606.03509},
  year    = {2026}
}

@inproceedings{yokoyama2024ovon,
  author    = {Yokoyama, Naoki and Ramrakhya, Ram and Das, Abhishek and Batra, Dhruv and Ha, Sehoon},
  title     = {{HM3D-OVON}: A Dataset and Benchmark for Open-Vocabulary Object Goal Navigation},
  booktitle = {IEEE/RSJ International Conference on Intelligent Robots and Systems (IROS)},
  year      = {2024},
  pages     = {5543--5550}
}

@article{liu2026stopwatch,
  author  = {Liu, Xinhao and Tian, Yunsheng and Qiu, Yuheng and Abbeel, Pieter and Chen, Xi and Shi, Guanya and Feng, Chen},
  title   = {{StopWatch}: Goal Grounding for Object-goal Navigation},
  journal = {arXiv preprint arXiv:2610.23841},
  year    = {2026}
}

@inproceedings{savva2019habitat,
  author    = {Savva, Manolis and Kadian, Abhishek and Maksymets, Oleksandr and Zhao, Yili and Wijmans, Erik and Jain, Bhavana and Straub, Julian and Liu, Jia and Koltun, Vladlen and Malik, Jitendra and Parikh, Devi and Batra, Dhruv},
  title     = {Habitat: A Platform for Embodied {AI} Research},
  booktitle = {IEEE/CVF International Conference on Computer Vision (ICCV)},
  year      = {2019}
}

@misc{google2026gemini4carbon,
  author       = {{Google DeepMind}},
  title        = {{Gemini 4 Carbon} Model Card},
  year         = {2026},
  month        = nov,
  url          = {https://deepmind.google/models/model-cards/gemini-4-carbon/}
}

@misc{openai2026gpt6astra,
  author       = {{OpenAI}},
  title        = {{GPT-6 Astra} System Card},
  year         = {2026},
  month        = sep,
  url          = {https://deploymentsafety.openai.com/gpt-6-astra}
}

@misc{qwen2026qwen38,
  author       = {{Qwen Team}},
  title        = {{Qwen3.8}: A New Bar for Coding and Cowork},
  year         = {2026},
  month        = aug,
  url          = {https://qwen.ai/blog?id=qwen3.8}
}

@inproceedings{yan2026ava,
  author    = {Yuxuan Yan and Shiqi Jiang and Ting Cao and Yifan Yang and Qianqian Yang and Yuanchao Shu and Yuqing Yang and Lili Qiu},
  title     = {{AVA}: Towards Agentic Video Analytics with Vision Language Models},
  booktitle = {Proceedings of the 23rd USENIX Symposium on Networked Systems Design and Implementation (NSDI)},
  year      = {2026}
}

@misc{internvlan1team2025internvlan1,
  author = {{InternVLA-N1 Team}},
  title  = {{InternVLA-N1}: An Open Dual-System Navigation Foundation Model with Learned Latent Plans},
  year   = {2025},
  url    = {https://huggingface.co/InternRobotics/InternVLA-N1-wo-dagger#citation}
}

@article{dang2026rynnbrain,
  author  = {Dang, Ronghao and Guo, Jiayan and Hou, Bohan and Leng, Sicong and Li, Kehan and Li, Xin and Liu, Jiangpin and Mao, Yunxuan and Wang, Zhikai and Yuan, Yuqian and Zhu, Minghao and Lin, Xiao and Bai, Yang and Jiang, Qian and Zhao, Yaxi and Zeng, Minghua and Gao, Junlong and Jiang, Yuming and Cen, Jun and Huang, Siteng and Wang, Liuyi and Zhang, Wenqiao and Liu, Chengju and Yang, Jianfei and Lu, Shijian and Zhao, Deli},
  title   = {{RynnBrain}: Open Embodied Foundation Models},
  journal = {arXiv preprint arXiv:2602.14979},
  year    = {2026},
  url     = {https://arxiv.org/abs/2602.14979}
}

@misc{openclaw2026,
 author = {{OpenClaw}},
 title = {{OpenClaw}: Memory Overview},
 year = {2026},
 url = {https://docs.openclaw.ai/concepts/memory}
}

@misc{hermes2026,
 author = {{Nous Research}},
 title = {{Hermes Agent}: Persistent Memory},
 year = {2026},
 url = {https://hermes-agent.nousresearch.com/docs/user-guide/features/memory}
}

@misc{pi2026,
 author = {Mario Zechner},
 title = {Pi: A Minimal Terminal Coding Harness},
 year = {2026},
 url = {https://github.com/earendil-works/pi}
}

@article{qian2026intentionnav,
  author = {Lin Qian and Shijie Li and Sihao Lin and Xuan Zhang and Bangya Liu and Yanran Li and Hujun Yin},
  title = {{IntentionNav}: A Benchmark for Intent-Driven Object Navigation from Implicit Human Instruction},
  journal = {arXiv preprint arXiv:2605.23187},
  year = {2026}
}

@article{zhou2026wemm,
  author = {Junjie Zhou and Ke Mei and Lei Li and Tianyi Wang and Fengyun Rao and Jing Lyu},
  title = {{WeMM-Embedding}: {WeChat} Multi-Modal Embedding Technical Report},
  journal = {arXiv preprint arXiv:2608.24053},
  year = {2026}
}

@article{bai2025qwen3vl,
  author = {Shuai Bai and Yuxuan Cai and Ruizhe Chen and Keqin Chen and Xionghui Chen and Zesen Cheng and Lianghao Deng and Wei Ding and Chang Gao and Chunjiang Ge and Wenbin Ge and Zhifang Guo and Qidong Huang and Jie Huang and Fei Huang and Binyuan Hui and Shutong Jiang and Zhaohai Li and Mingsheng Li and Mei Li and Kaixin Li and Zicheng Lin and Junyang Lin and Xuejing Liu and Jiawei Liu and Chenglong Liu and Yang Liu and Dayiheng Liu and Shixuan Liu and Dunjie Lu and Ruilin Luo and Chenxu Lv and Rui Men and Lingchen Meng and Xuancheng Ren and Xingzhang Ren and Sibo Song and Yuchong Sun and Jun Tang and Jianhong Tu and Jianqiang Wan and Peng Wang and Pengfei Wang and Qiuyue Wang and Yuxuan Wang and Tianbao Xie and Yiheng Xu and Haiyang Xu and Jin Xu and Zhibo Yang and Mingkun Yang and Jianxin Yang and An Yang and Bowen Yu and Fei Zhang and Hang Zhang and Xi Zhang and Bo Zheng and Humen Zhong and Jingren Zhou and Fan Zhou and Jing Zhou and Yuanzhi Zhu and Ke Zhu},
  title = {{Qwen3-VL} Technical Report},
  journal = {arXiv preprint arXiv:2511.21631},
  year = {2025}
}

\end{document}